%% file: main.tex
\documentclass{article}

\usepackage{microtype}
\usepackage{graphicx}
\usepackage{subcaption}
\usepackage{booktabs}
\usepackage{multirow}
\usepackage{enumitem}
\usepackage{xcolor}
\usepackage{colortbl}
\definecolor{tabMute}{HTML}{767F91}                     %
\definecolor{tabSave}{HTML}{A84B07}                     %
\definecolor{tabAdaInk}{HTML}{8B5CF6}                  %
\colorlet{tabAda}{tabAdaInk!12}                         %
\usepackage{tikz}                                       %
\usetikzlibrary{arrows.meta,calc}
\DeclareMathSizes{7.5}{7}{5}{5}
\DeclareMathSizes{6.5}{6}{5}{5}
\PassOptionsToPackage{hyphens}{url}     %
\usepackage{hyperref}
\usepackage{algorithm}
\usepackage{algorithmic}

\usepackage[preprint]{icml2027}

\usepackage{amsmath}
\usepackage{amssymb}
\usepackage{mathtools}
\usepackage{amsthm}
\usepackage[capitalize,noabbrev]{cleveref}

\input{tables/numbers}

\newcommand{\method}{SkipStop}
\newcommand{\tok}[1]{\texttt{#1}}                       %
\newcommand{\nothink}{\varnothing}                      %
\newcommand{\think}{\tok{<think>}}
\newcommand{\ethink}{\tok{</think>}}
\newcommand{\nl}{\tok{\textbackslash n}}
\newcommand{\nlnl}{\tok{\textbackslash n\textbackslash n}}
\newcommand{\KL}{\mathrm{KL}}
\newcommand{\BCE}{\mathrm{BCE}}

\icmltitlerunning{SkipStop: Self-Distilling Whether and How Long to Think without a Verifier}

\begin{document}

\twocolumn[
  \icmltitle{SkipStop: Self-Distilling Whether and How Long to Think without a Verifier}

  \icmlsetsymbol{equal}{*}

  \begin{icmlauthorlist}
    \icmlauthor{Lang Lin}{equal,ut}
    \icmlauthor{Xinyang Liu}{equal,ut}
    \icmlauthor{Chengzhong Wang}{equal,vt}
    \icmlauthor{Tianyu Chen}{ut}
    \icmlauthor{Shengwei An}{vt}
    \icmlauthor{Mingyuan Zhou}{ut}
  \end{icmlauthorlist}

  \icmlaffiliation{ut}{The University of Texas at Austin}
  \icmlaffiliation{vt}{Virginia Tech}
  \icmlcorrespondingauthor{Mingyuan Zhou}{mingyuan.zhou@mccombs.utexas.edu}

  \icmlkeywords{Efficient Reasoning, Adaptive Thinking, Large Language Models, Distillation}

  \vskip 0.3in
]

\printAffiliationsAndNotice{\icmlEqualContribution}

\input{sections/abstract}
\input{sections/intro}
\input{sections/related}
\input{sections/prelim}
\input{sections/method}
\input{sections/experiments}
\input{sections/conclusion}

\input{sections/statements}

\bibliography{references}
\bibliographystyle{icml2027}

\newpage
\appendix
\onecolumn
\input{sections/appendix}

\end{document}

%% file: tables/numbers.tex
\newcommand{\nTrainAll}{32{,}000}

\newcommand{\nTrainPerTier}{2{,}000}
\newcommand{\nDevAll}{800}

\newcommand{\nSignalAll}{1{,}600}
\newcommand{\nEvalSets}{25}
\newcommand{\nEvalProblems}{10{,}505}
\newcommand{\nPerDomainRound}{128}
\newcommand{\nPerRound}{512}
\newcommand{\nStepProblems}{64}
\newcommand{\nStepsPerRound}{8}

%% file: sections/abstract.tex
\begin{abstract}
Hybrid reasoning models leave it to the user whether to think, and once thinking, they often think far longer than a
problem requires.
Existing methods learn the choice by reinforcement learning against a verifier of final answers, which scores only
complete responses and must be built for each domain.
We observe that the model can supervise itself: thinking that leaves its answer distribution unchanged cannot change
its expected accuracy, so a frozen copy of the model can act as a teacher that tells, without reference answers,
whether to think and where in the thinking the answer settles.
We introduce \method{}, which treats the thinking length as a stopping time and learns it by self-distillation from
this teacher: a cross-entropy loss fits the probability of not thinking to a soft label, a survival loss places the
end of the thinking at the settled point, and two on-policy KL losses distill the teacher's answers after thinking
into the no-think responses and keep the thinking close to the teacher.
Trained jointly on mathematics, code, science, and function calling, a single model generates 40\% fewer tokens than
thinking mode at nearly the same accuracy, a larger saving than that of any baseline within one point of it, and
halves the wait for an answer on easy problems.
In multi-turn code and tool use, only \method{} saves more than 20\% of the thinking tokens on every test while
staying within 3 points of thinking mode.
\end{abstract}

%% file: sections/intro.tex
\section{Introduction}
\label{sec:intro}

\begin{figure*}[t]
\centering
\includegraphics[width=\textwidth]{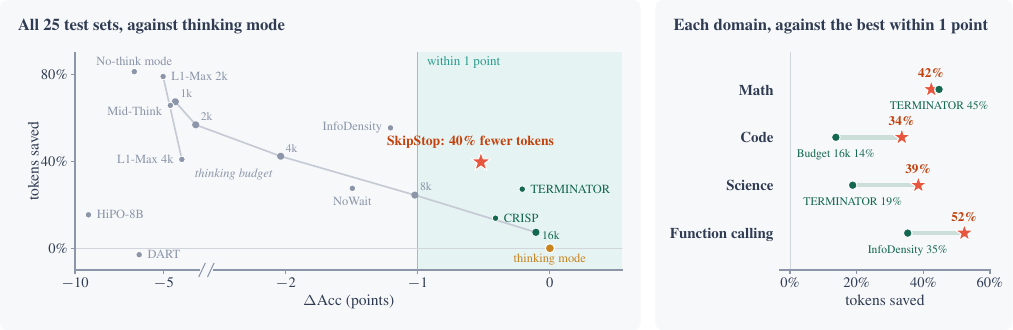}
\caption{\textbf{\method{} generates 40\% fewer tokens than thinking mode at 0.52 points lower accuracy, the largest
saving among the methods within one point of it.} Left: tokens saved against the difference in accuracy
($\Delta$Acc, points) over all \nEvalSets{} test sets, both paired with thinking mode on the same problems. The
shaded region lies within one point of thinking mode, lines join the thinking budgets of 1k to 16k tokens and the two
budgets of L1-Max, and the accuracy axis is compressed below $-2.6$ points. Right: in each domain, \method{} (star)
against the method within one point of thinking mode that saves the most tokens there (dot), chosen among all
methods, including the three thresholds of DEER, which covers mathematics and science only.}
\label{fig:front}
\end{figure*}

Reasoning models answer hard problems more accurately when they think before they respond
\citep{jaech2024o1,guo2025deepseekr1}, but every thinking token adds to the cost of a request and to the time before
the answer appears.
Hybrid reasoning models make thinking a switch \citep{yang2025qwen3}.
In thinking mode, the model writes a chain of thought in a thinking block before its response, and in no-think mode
it leaves the block empty and responds at once, usually with far less reasoning.
The user sets the switch for each request, although the value of thinking varies widely across problems.
On ARC-Easy, Qwen3-8B is 98.0\% accurate without thinking and 98.3\% with it, at 3.2 times the tokens, whereas on
AIME24 and AIME25 thinking raises its accuracy from 25.1\% to 70.9\%.
Once it thinks, a reasoning model also tends to keep thinking long after its answer is settled
\citep{chen2024overthinking}.

A model should therefore decide by itself, for each problem, whether to think and, once thinking, when to stop, which
needs no router or second model at inference.
Methods based on reinforcement learning learn these decisions against a verifier of the final answer, rewarding a
correct answer after a choice between the modes
\citep{tu2025autothink,fang2025thinkless,zhang2025adaptthink,deng2025hipo} or a correct answer that is short
\citep{arora2025efficient,aggarwal2025l1}.
Such a reward is \emph{outcome-only}.
It scores a complete response, so it cannot tell at which point of a thinking the answer was already settled, and it
needs a verifier for every domain, such as an equivalence checker for mathematics, a sandbox with unit tests for code,
or a checker for function calls.
Methods that instead stop once the answer stops changing \citep{liu2025answer,brown2026settle} need no reference
answers, but they must generate an answer at every checkpoint and check whether it changed, which only works for short
answers as in mathematics, and they never decide whether to think.
This raises the question: \emph{can a model learn when to think and when to stop from its own answers, without
checking any of them during training?}

The signal lies in the distribution of the final answers that the model gives.
If a thinking leaves this distribution unchanged, it cannot change the expected accuracy, whatever the grader, and in
general the accuracy that a thinking can add is bounded by a divergence between the answer distributions with and
without it (\cref{sec:method_labels}).
A frozen copy of the model can measure such divergences on any prompt without a reference answer.
Comparing its answers without thinking and after a full thinking indicates whether thinking can help on a problem at
all, and comparing its answers after a prefix of a thinking and after the full thinking finds the \emph{settled point},
after which further thinking no longer changes the answers.
On an easy problem, the answers change little with thinking or settle early, and on a hard problem they settle late
or never, so the two signals allocate thinking by difficulty without being told the difficulty.

We therefore propose \method{}, which trains the model by self-distillation from this frozen copy, the teacher
(\cref{fig:overview}).
It treats the length of the thinking as a stopping time $T$, with $T=0$ when the model skips the thinking.
A cross-entropy loss fits the probability of $T=0$ to a soft label of how likely skipping suffices, and a survival loss
on the cumulative distribution of $T$, computed over the thinking of the teacher, places the end of the thinking at the
settled point.
Two on-policy KL losses on the model's own samples, weighted by the same label, distill what the teacher answers after
thinking into the no-think responses and keep the thinking close to the teacher.
Since the teacher supplies every target, the training targets need no reference answers, and one recipe applies to
mathematics, code, science, and function calling, and to every step of a multi-turn interaction.

We train a single model jointly on mathematics, code, science, and function calling and compare it on \nEvalSets{}
test sets with the thinking and no-think modes and ten baselines, five that limit or route the thinking at inference
time and five released models trained for efficient thinking (\cref{sec:exp_setup}).
\method{} generates 40\% fewer tokens than thinking mode at nearly the same accuracy, while the other methods within
one point of thinking mode save at most 27\% (\cref{fig:front}).
It also allocates thinking by difficulty.
On the easiest problems, it skips the thinking on 40\% of the samples and generates 55\% fewer tokens than thinking
mode, which halves the wait for the answer to begin, while on the hardest ones it skips the thinking on only 12\%
and saves 36\%.
On four multi-turn tests of code and tool use, \method{} saves 23\% to 35\% of the thinking tokens at a loss of at most
2.9 points, a balance that none of the baselines compared on these tests strikes on all four.
Our contributions are as follows.
\begin{itemize}[leftmargin=*]
  \item \textbf{A verifier-free signal for adaptive thinking.}
  We show that the divergence between the answer distributions of a model with and without a thinking bounds the
  accuracy that the thinking can add, so a frozen copy of the model can tell whether to think and where to stop,
  without reference answers or a verifier.
  \item \textbf{Fast and slow thinking in one model.}
  We propose \method{}, which trains a single model by self-distillation to do what systems of separate fast and slow
  models do: skip the thinking where it is not needed, shorten it on
  easy problems, and keep it on hard ones, all within native inference.
  \item \textbf{One model across domains.}
  Trained jointly on mathematics, code, science, and function calling, a single model generates 40\% fewer tokens
  than thinking mode at nearly the same accuracy, a larger saving than that of any baseline within one point of it,
  and it halves the wait for an answer on easy problems.
\end{itemize}

%% file: sections/related.tex
\section{Related Work}
\label{sec:related}

\paragraph{Fast and slow thinking.}
Dual-process theories separate fast, intuitive thinking from slow, deliberate thinking, often called System~1 and
System~2 \citep{kahneman2011thinking,evans2013dual}.
Language models have mostly realized the two as cooperating components, such as a small fast model paired with a
large slow one \citep{lin2023swiftsage}, a controller that divides a plan between fast and slow planners
\citep{saha2025system1x}, or a System One model such as Jev, which returns calibrated typed decisions and leaves
open-ended generation to language models
\citep{typesafe2026jev,wang2026loopseek,lin2026s1arena,huang2026blade}.
Dualformer trains one model that can run in either mode \citep{su2025dualformer}.
Instead of building a system in which fast and slow components cooperate, \method{} internalizes adaptive thinking
into a single model that decides by itself whether to think and when to stop.
It needs no router, second model, or extra call, and it decodes like any language model, so it keeps native inference
with the KV caches of serving systems such as vLLM \citep{kwon2023vllm} and SGLang \citep{zheng2024sglang}.

\paragraph{Efficient and adaptive thinking.}
Reasoning models often think longer than a problem needs \citep{chen2024overthinking}.
Most methods shorten the thinking with length rewards, fine-tuning, prompting, or rules at inference
\citep{han2025tale,kimi2025k15,muennighoff2025s1,arora2025efficient,xu2025chainofdraft,aggarwal2025l1,wang2025nowait,luo2025o1pruner,yang2025deer,han2026jet,wang2026eat,song2026thinkbrake,yang2026midthink,huang2026sage,wei2026infodensity},
and adaptive methods learn whether to think by reinforcement learning with a verifier or a reward model
\citep{tu2025autothink,fang2025thinkless,zhang2025adaptthink,jiang2025lhrm,deng2025hipo,kassenaar2026learning} or with
the likelihood of a reference answer \citep{desabbata2024rational}, or decide from the agreement of no-think drafts
\citep{lee2026dart}.
Closest to our stopping signal, several methods stop where the answers read out from the thinking stop changing, by
a rule at inference \citep{liu2025answer}, an added classifier \citep{liu2025answer,wang2026estar}, or training of the
end-of-thinking token \citep{brown2026settle}, and TERMINATOR trains a predictor of the point at which the final
answer first appears in the thinking \citep{nagle2026terminator}.
\method{} instead measures how far the whole answer distribution still is from its final form, which also registers
changes in confidence and bounds the accuracy gap under any grader, and it uses this one signal for both decisions,
with no verifier or reference answer, no added predictor, and no extra samples at inference.

\paragraph{Distillation from thinking.}
On-policy distillation trains a student on its own samples with the token distributions of a teacher
\citep{agarwal2024gkd}, and the weight of this supervision can decay along the rollout as a survival process
\citep{liu2026matchwhilealive}.
A teacher that sees a thinking can teach a student that sees none or only part of it
\citep{yu2024distilling,silvestri2026trsd,kalwar2026masked,ren2026thinkopd}.
CRISP distills the effect of a concise instruction into the model itself \citep{sang2026crisp}, self-distillation
with privileged context can suppress verification and backtracking \citep{kaur2026rethinking,peng2026diagnosing},
and an on-policy teacher rarely signals an earlier stop than the student \citep{li2026solving}.
\method{} uses the teacher with a thinking only for the no-think responses, keeps the thinking close to the teacher
without privileged context, and trains the stop with a loss of its own.

%% file: sections/prelim.tex
\section{Preliminaries}
\label{sec:prelim}

\paragraph{Two modes of a hybrid model.}
A hybrid model $\pi$ responds to a prompt $x$ in one of two modes.
In Qwen3 \citep{yang2025qwen3}, whose tokens we use throughout, the two responses are
\begin{equation}
  \begin{array}{@{}l@{\quad}c@{\;}l@{\;}c@{\;}c@{\;}c@{\;}c@{}}
    \text{thinking:} & \think & \nl & z & \ethink & \nlnl & y\\
    \text{no-think:} & \think & \nlnl & & \ethink & \nlnl & y
  \end{array}
  \label{eq:response}
\end{equation}
where \nl{} is a line break, and other hybrid models use other tokens for the same purpose.
In thinking mode, the model writes a thinking $z=(z_1,\dots,z_T)$ of $T$ tokens between \think{} and \ethink{}, and
then its answer $y$.
In no-think mode, the chat template inserts an empty thinking block, so $T=0$, written $z=\nothink$.
The model then writes only $y$, which we call a direct answer, although it may still contain some reasoning.
The model can also skip the thinking by itself, by writing \nlnl\ethink{} right after \think{}, which it does with
probability
\begin{equation}
  p_\nothink(x)=\pi(\nlnl\ethink\mid x,\think).
  \label{eq:pnothink}
\end{equation}
A hybrid model leaves this decision to the user, who selects the mode for each request.
\method{} trains the model to make it (\cref{sec:method_route}).

\paragraph{The stopping time of a thinking.}
We treat the length $T$ of the thinking as a stopping time, a survival view that \citet{liu2026matchwhilealive} also
take for on-policy distillation.
Once a thinking has begun, the model may write \ethink{} at any position.
Let $h_t=\pi(\ethink\mid x,z_{<t})$ be the probability that it ends the thinking at position $t$.
The thinking survives the first $t$ positions with probability $S(t)$ and has ended by position $c$ with probability
$F(c)$,
\begin{equation}
  S(t)=\prod_{i\le t}(1-h_i),\qquad F(c)=1-S(c).
  \label{eq:survival}
\end{equation}
Together, $p_\nothink(x)$ and $h_t$ set whether and how long the model thinks.

\paragraph{Answer distributions.}
An answer $y$ follows a thinking $z$, which may also be the empty thinking $\nothink$ of no-think mode or a prefix
$z_{\le c}$ closed by \ethink{}.
We write $\pi(y\mid x,z)$ for the probability of the whole answer and $\pi^{z}_{t}=\pi(\cdot\mid x,z,y_{<t})$ for the
next-token distribution at position $t$ of $y$.
By the chain rule of the KL divergence, the divergence between two answer distributions is the expected sum of the
next-token divergences along answers drawn from the first,
\begin{equation}
  \begin{split}
    &\KL\big(\pi(\cdot\mid x,z)\,\big\|\,\pi(\cdot\mid x,z')\big)\\
    &\qquad=\mathbb{E}_{y\sim\pi(\cdot\mid x,z)}\Big[\sum_{t=1}^{|y|}\KL\big(\pi^{z}_{t}\,\big\|\,\pi^{z'}_{t}\big)\Big],
  \end{split}
  \label{eq:chain}
\end{equation}
so the per-token divergences along sampled answers estimate it without bias.
We sum over every token of an answer rather than over its final span only, since the reasoning that precedes the
final span already determines it.

\paragraph{Setup.}
The base model $\pi_0$ stays frozen.
The student $\pi_\theta$ is $\pi_0$ with a LoRA adapter \citep{hu2022lora}, so $\pi_0$ is the student with its adapter
disabled, and $\pi^{z}_{0,t}$ and $\pi^{z}_{\theta,t}$ denote the next-token distributions of the two.
Training uses prompts only: all labels come from $\pi_0$, and no loss uses a reference answer or a verifier.
At test time, the student generates as for a user, from a plain chat prompt with nothing prefilled and one sampling
setting, and decides by itself whether to think and when to stop.

%% file: sections/method.tex
\section{Method}
\label{sec:method}

\begin{figure*}[t]
\centering
\input{figures/fig2_overview}
\caption{\textbf{Overview of \method{}.} Left: the frozen model $\pi_0$ labels its own prompts, with no reference
answers or verifier. How far its direct answers are from its answers after thinking, $\hat D_{\KL}(x)$, sets the thinking
label $q(x)$ (top), and the first checkpoint after which its answers stay within $\tau_e$ of those after the full
thinking is the settled point $c_{j^\star}$ (bottom). Right: the student $\pi_\theta$ is trained on the four losses
together (\cref{eq:total}). It learns to skip the thinking with probability $q(x)$ ($\mathcal{L}_{\mathrm{route}}$), and two on-policy KL losses distill the answers after thinking
into its direct answers ($\mathcal{L}_{\mathrm{fast}}$) and keep its thinking close to $\pi_0$
($\mathcal{L}_{\mathrm{slow}}$) (top). On the thinking of $\pi_0$, it learns to think until $c_{j^\star}$ and then
stop ($\mathcal{L}_{\mathrm{stop}}$) (bottom). The thinking in the bottom row is one example, with a checkpoint at
the end of each sentence; the histograms, divergences, and stop probabilities are illustrative.}
\label{fig:overview}
\end{figure*}
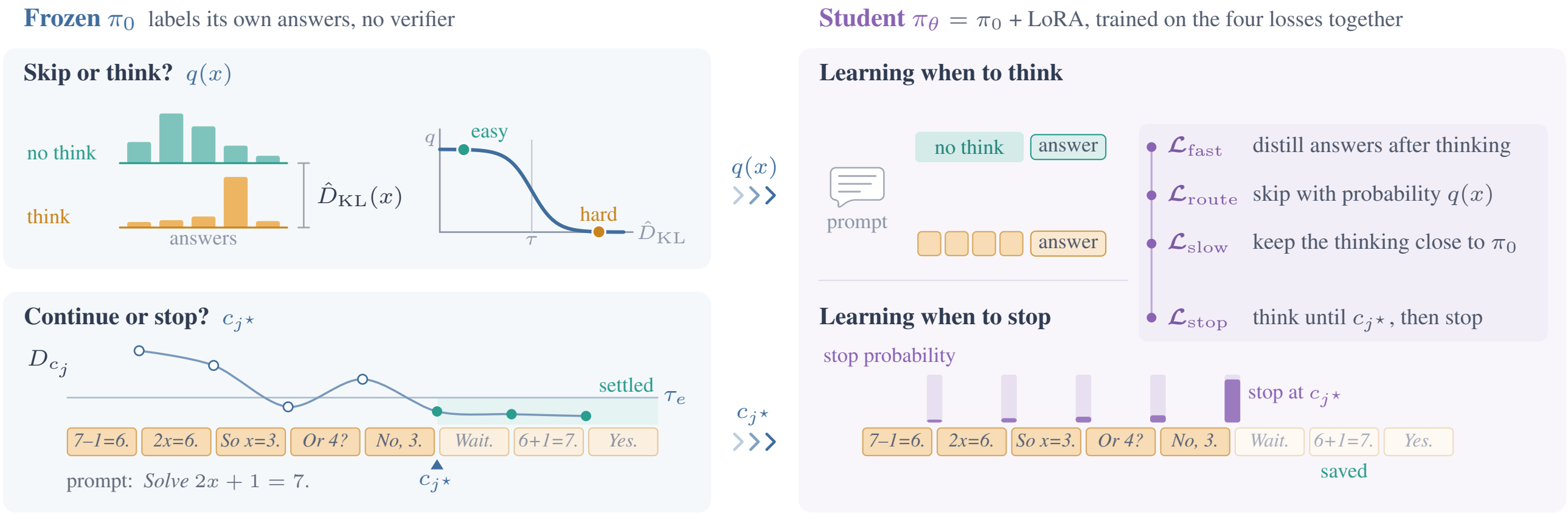

\method{} trains the student by self-distillation from a frozen copy $\pi_0$ of the model (\cref{fig:overview}).
$\pi_0$ supplies the labels of when to think and when to stop and serves as the teacher on the student's own samples.
\Cref{sec:method_labels} derives the two labels from one rule, \cref{sec:method_route,sec:method_stop} train the
decision to think and the end of the thinking, and \cref{sec:method_training} describes the training procedure, also
for multi-turn dialogues.

\subsection{When Does Thinking Change the Answer?}
\label{sec:method_labels}

\paragraph{Thinking divergence.}
No-think mode suffices for a problem when the model would give the same answers without thinking as after thinking.
Without a verifier, neither answer can be scored, but we can still measure how much thinking changes the answer
distribution.
We define the thinking divergence as the expected divergence of the direct answers from the answers after a thinking,
\begin{equation}
  D(x)=\mathbb{E}_{z\sim\pi_0(\cdot\mid x)}\Big[\KL\big(\pi_0(\cdot\mid x,\nothink)\,\big\|\,\pi_0(\cdot\mid x,z)\big)\Big].
  \label{eq:div}
\end{equation}
$D(x)$ is zero when thinking leaves the answer distribution unchanged, and it is large when thinking moves the model
toward answers that it rarely gives directly.

\paragraph{What the divergence guarantees.}
$D(x)$ bounds the accuracy that thinking can add.
For any grader $g(x,y)\in[0,1]$, let $a(z)=\mathbb{E}_{y\sim\pi_0(\cdot\mid x,z)}[g(x,y)]$ be the expected accuracy of
the answers after a thinking $z$.
Since $|a(z)-a(z')|$ is at most the total variation distance between the two answer distributions, Pinsker's
inequality and the concavity of the square root give
\begin{equation}
  \big|\mathbb{E}_{z\sim\pi_0(\cdot\mid x)}\,a(z)-a(\nothink)\big|\le\sqrt{D(x)/2}.
  \label{eq:bound}
\end{equation}
A small $D(x)$ thus certifies, for every grader at once, that thinking cannot change the expected accuracy by much,
and computing it requires no grader.
Where $D(x)$ is too large for the bound to be informative, it still ranks problems by how much thinking changes their
answers.

\paragraph{Thinking label.}
With thinkings $Z$ and direct answers $Y$ sampled from $\pi_0$, the chain rule of \cref{eq:chain} gives the estimate
\begin{equation}
  \hat D(x)=\frac{1}{|Z||Y|}\sum_{z\in Z}\sum_{y\in Y}\sum_{t=1}^{|y|}\KL\big(\pi^{\nothink}_{0,t}\,\big\|\,\pi^{z}_{0,t}\big),
  \label{eq:divhat}
\end{equation}
and the thinking label is a soft threshold on it,
\begin{equation}
  q(x)=\sigma\big((\tau-\hat D(x))/s\big),
  \label{eq:label}
\end{equation}
with a threshold $\tau$ and a scale $s$ for each domain.
The threshold sets how much the answer must change for the thinking to be worth its tokens, and
Appendix~\ref{app:label} derives the sigmoid as the optimal choice in this trade-off.
The label depends on $\pi_0$ alone, so it stays fixed while the student changes, and each problem is labeled once.

\paragraph{Calibration.}
We calibrate $\tau$ and $s$ on a small set of graded problems per domain.
On these problems, $\pi_0$ answers with and without thinking, and a problem needs thinking if its accuracy without
thinking falls short of that with thinking by more than a margin.
We choose $\tau$ so that the labels skip only a small share of the problems that need thinking, and set $s$ in
proportion to $\tau$, which makes $q(x)$ a function of $\hat D(x)/\tau$ alone, equally soft in every domain.
This is done once, before training (\cref{sec:exp_setup}, Appendix~\ref{app:hparams}).

\paragraph{Stopping label.}
The same comparison locates the point at which a thinking has done its work.
By the argument of \cref{eq:bound}, answering after a prefix $z_{\le c}$ instead of the full thinking $z$ changes the
expected accuracy by at most $\sqrt{\KL(\pi_0(\cdot\mid x,z_{\le c})\,\|\,\pi_0(\cdot\mid x,z))/2}$.
We measure this divergence per token along the answer $A$ that $\pi_0$ gives after the full thinking, which needs no
further sampling,
\begin{equation}
  D_c=\frac{1}{|A|}\sum_{t=1}^{|A|}\KL\big(\pi^{z_{\le c}}_{0,t}\,\big\|\,\pi^{z}_{0,t}\big),
  \label{eq:trunc}
\end{equation}
at up to $J$ checkpoints $c_1<\dots<c_J$, one sentence end drawn at random in each of $J$ equal spans of the
thinking.
A single small $D_c$ does not show that the answer has settled, since the model may still revise it later.
We therefore place the settled point at the first checkpoint from which every later checkpoint stays below a
threshold $\tau_e$,
\begin{equation}
  j^\star=\min\{\,j: D_{c_k}<\tau_e\ \text{for all}\ k\ge j\,\}.
  \label{eq:settled}
\end{equation}
The thinking should then end in $(c_{j^\star-1},c_{j^\star}]$, which we write as the target probabilities
$F^\star_j=\mathbf{1}[j\ge j^\star]$ of having ended by $c_j$.
A thinking without a settled checkpoint has $F^\star_j=0$ for all $j$ and runs to its natural end.

\paragraph{One rule.}
Both labels apply one rule: end the thinking at the first point from which the answer no longer changes.
The thinking label applies it at $T=0$, comparing the direct answer with the answer after thinking, and the stopping
label applies it within the thinking, comparing a prefix with the full thinking.
Together they allocate thinking by difficulty.
An easy problem has a high $q(x)$ or an early settled point, so the student learns to skip the thinking or to stop
early, whereas a hard problem has a low $q(x)$ and a late settled point or none, so the student learns to keep
thinking as long as $\pi_0$ does.

\subsection{Learning When to Think}
\label{sec:method_route}

The route loss teaches the model to choose between skipping and thinking, the distillation of direct answers carries
what the thinking knows into the direct answers, and the thinking term keeps the thinking intact, so that both
abilities stay in one model.

\paragraph{Route loss.}
The student learns the decision $p_\nothink(x)$ of \cref{eq:pnothink} from the thinking label with a binary
cross-entropy,
\begin{equation}
  \mathcal{L}_{\mathrm{route}}=\BCE\big(p_\nothink(x),q(x)\big),
  \label{eq:route}
\end{equation}
which is minimized at $p_\nothink(x)=q(x)$.
Given the calibrated $\tau$ and $s$, \cref{eq:label} computes $q(x)$ directly from the divergence $\hat D(x)$, so
training labels every prompt without a verifier.
Since skipping takes several tokens, training minimizes a token-level upper bound of this loss with the same minimum
(Appendix~\ref{app:route}).

\paragraph{Direct answers.}
Routing a problem to no-think mode is only as good as the direct answer.
We therefore distill the answer distribution of the frozen model after thinking into the student's direct answers.
On the student's own direct answers $Y_\theta$, a teacher that has seen a thinking of $\pi_0$ scores each token,
\begin{equation}
  \mathcal{L}_{\mathrm{fast}}=\frac{q(x)}{|Y_\theta||Z|}\sum_{y\in Y_\theta}\sum_{z\in Z}\frac{1}{|y|}
  \sum_{t=1}^{|y|}\KL\big(\pi^{\nothink}_{\theta,t}\,\big\|\,\pi^{z}_{0,t}\big),
  \label{eq:fast}
\end{equation}
which is an on-policy distillation \citep{agarwal2024gkd} from a teacher with privileged context.
The weight $q(x)$ is low on hard problems, since their reasoning cannot be distilled into a direct answer, and
training on them would teach the student to guess.

\paragraph{Thinking.}
The route loss and the distillation change weights that the thinking shares.
To keep the thinking of the student close to that of $\pi_0$, we add on a think rollout $w=(z,y)$ of the student
\begin{multline}
  \mathcal{L}_{\mathrm{slow}}=\max\big(1-q(x),\beta_{\min}\big)\\
  \times\frac{1}{|w|}\sum_{t}\KL\big(\pi_\theta(\cdot\mid x,w_{<t})\,\big\|\,\pi_0(\cdot\mid x,w_{<t})\big).
  \label{eq:slow}
\end{multline}
The weight makes the anchor strongest on the problems that need thinking, where $1-q(x)$ is large, and never falls
below $\beta_{\min}$.
Teacher and student see the same context, so this term is zero at the start of training.
Here we give the teacher no privileged context, since self-distillation with privileged context can suppress the
verification and backtracking of thinking models \citep{kaur2026rethinking,peng2026diagnosing}.

\subsection{Learning When to Stop}
\label{sec:method_stop}

\paragraph{Survival loss.}
Once the student thinks, its thinking should end at the settled point of the frozen model's thinking.
We feed the thinking $z$ of $\pi_0$ to the student with teacher forcing, which gives $h_t$ at every position, and thus
$S$ and $F$ by \cref{eq:survival}.
The target requires the thinking to survive the checkpoints before $c_{j^\star}$ and to have ended by $c_{j^\star}$.
With $m=\sum_{t\ge c_{j^\star}}h_t\big/\sum_t h_t$ the share of the stopping probability at or after $c_{j^\star}$,
\begin{equation}
  \begin{split}
    \mathcal{L}_{\mathrm{stop}}={}&-\frac{1}{J}\Big[\sum_{j<j^\star}\log S(c_j)+\log F(c_{j^\star})\Big]\\
    &-\log m.
  \end{split}
  \label{eq:stop}
\end{equation}
Without a settled checkpoint, the bracket becomes $\sum_{j\le J}\log S(c_j)$ and the term $-\log m$ is dropped.
Raising $h_t$ can also raise the probability of \ethink{} in the answer $A$ after the thinking, which a part of the
auxiliary loss keeps near zero (Appendix~\ref{app:guards}).

\paragraph{Why every position.}
A simpler loss would train $h_t$ at the checkpoints alone, as one binary decision per checkpoint.
Sampling, however, can end the thinking at any position between the checkpoints, where such a loss leaves $h_t$
unconstrained.
Small probabilities at many untrained positions add up, since the chance of a stop among them is
$1-\prod_t(1-h_t)\approx\sum_t h_t$, so the thinking can end before the answer has settled even when every checkpoint
decision is right.
In \cref{eq:stop}, $S(c_j)$ is a product over every position up to $c_j$, so a stop anywhere before the settled point
is penalized.
Appendix~\ref{app:survival} derives \cref{eq:stop}, including the share term $-\log m$.

\subsection{Training}
\label{sec:method_training}

\paragraph{Objective.}
The loss for a prompt is
\begin{equation}
  \mathcal{L}=\mathcal{L}_{\mathrm{route}}+\mu\,\mathcal{L}_{\mathrm{fast}}+\lambda\,\mathcal{L}_{\mathrm{stop}}
    +\beta\,\mathcal{L}_{\mathrm{slow}}+\mathcal{L}_{\mathrm{aux}},
  \label{eq:total}
\end{equation}
with the thresholds $\tau$, $s$, and $\tau_e$ and the weights $\mu$ and $\lambda$ set for each domain
(\cref{sec:exp_setup}).
The auxiliary loss $\mathcal{L}_{\mathrm{aux}}$ keeps the output in the format of the
original chat template (Appendix~\ref{app:guards}).

\paragraph{Rounds.}
Training proceeds in rounds (\cref{alg:round}).
Each round draws the same number of prompts from each domain, never repeating a prompt, and shuffles them into one
list, so that every optimizer step mixes the domains.
The student samples think and no-think rollouts for each prompt, while the labels and $\mathcal{L}_{\mathrm{fast}}$
use thinkings and direct answers of $\pi_0$, which do not depend on the student and are computed once per prompt.

\begin{algorithm}[t]
\caption{One round of \method{} training}
\label{alg:round}
\begin{algorithmic}[1]
\REQUIRE student $\pi_\theta$, frozen model $\pi_0$, training prompts and thresholds of each domain
\STATE Draw $N$ prompts per domain and shuffle them into one list
\FOR{each prompt $x$}
  \STATE Sample think and no-think rollouts from $\pi_\theta$
  \STATE Take thinkings $Z$ and direct answers $Y$ of $\pi_0$ (cached)
  \STATE Label $q(x)$ by \cref{eq:label}, and $j^\star$ on a thinking of $\pi_0$ by \cref{eq:settled}
\ENDFOR
\FOR{each minibatch of prompts}
  \STATE Accumulate the gradient of $\mathcal{L}$ (\cref{eq:total}) and update the adapter
\ENDFOR
\end{algorithmic}
\end{algorithm}

\paragraph{Inference.}
The trained student generates normally.
It writes the no-think output itself when it decides not to think, and it ends its thinking with \ethink{} when it
decides to stop, so inference needs no threshold, no extra model call, and no change to the serving stack.

\paragraph{Multi-turn interaction.}
In a multi-turn dialogue, such as that of an agent calling tools or repairing its code, every reply of the assistant
faces the same two decisions, with the dialogue so far as its prompt.
\method{} therefore turns each step of the dialogues that the student itself plays into a problem and keeps the labels
and the losses unchanged, so training still needs neither a reward from the environment nor a verifier.

%% file: figures/fig2_overview.tex
\definecolor{ovInk}{HTML}{2F3B52}
\definecolor{ovMute}{HTML}{8C96A8}
\definecolor{ovBlue}{HTML}{3F6E9E}
\definecolor{ovViolet}{HTML}{8A63B5}
\definecolor{ovTeal}{HTML}{2A9D8F}
\definecolor{ovAmber}{HTML}{E9A23B}
\definecolor{ovAmberD}{HTML}{C98420}
\newcommand{\ovL}[2]{\makebox[0.93cm][l]{\fontsize{7.5}{9}\selectfont\color{ovViolet!90!black}$\boldsymbol{\mathcal{L}}_{\mathrm{#1}}$}%
  {\color{ovInk!85}#2}}
\newcommand{\ovChev}[4]{%
  \foreach \i/\o in {#4}
    \draw[#3!\o, line width=0.85pt, line cap=round, line join=round]
      ({#1-0.22+0.175*\i},{#2+0.085}) -- ++(0.085,-0.085) -- ++(-0.085,-0.085);}
\newcommand{\ovThinking}[4]{%
  \foreach \w [count=\k from 0] in {{7--1=6.}, {2x=6.}, {So x=3.}, {Or 4?}, {No, 3.}} {%
    \draw[sent] ({#1+0.81*\k},#2) rectangle ++(0.75,0.3);
    \node[word] at ({#1+0.81*\k+0.375},#2+0.15) {\w};}
  \foreach \w [count=\k from 5] in {{Wait.}, {6+1=7.}, {Yes.}} {%
    \draw[#3] ({#1+0.81*\k},#2) rectangle ++(0.75,0.3);
    \node[word, text=#4] at ({#1+0.81*\k+0.375},#2+0.15) {\w};}}
\begin{tikzpicture}[x=1cm, y=1cm, font=\fontsize{7}{8.4}\selectfont, text=ovInk, line cap=round,
  >={Stealth[length=3.2pt, width=2.7pt]},
  note/.style={font=\fontsize{6.5}{7.8}\selectfont, text=ovMute, inner sep=1pt},
  head/.style={anchor=base west, inner sep=0pt},
  title/.style={anchor=base west, inner sep=0pt, font=\fontsize{7.5}{9}\selectfont},
  loss/.style={anchor=west, inner sep=1pt},
  box/.style={anchor=west, rounded corners=1.5pt, line width=0.4pt, inner xsep=2.4pt, inner ysep=1.2pt,
    minimum height=0.27cm, font=\fontsize{6.5}{7.8}\selectfont},
  dans/.style={box, fill=ovTeal!16, draw=ovTeal, text=ovInk!85},
  tans/.style={box, fill=ovAmber!24, draw=ovAmberD!80, text=ovInk!85},
  sent/.style={fill=ovAmber!38, draw=ovAmberD!70, line width=0.4pt, rounded corners=1.2pt},
  sentlo/.style={fill=ovAmber!16, draw=ovAmberD!45, line width=0.4pt, rounded corners=1.2pt},
  sentgh/.style={fill=ovAmber!6, draw=ovAmberD!28, line width=0.4pt, rounded corners=1.2pt},
  axis/.style={draw=ovMute, line width=0.4pt},
  word/.style={font=\fontsize{6}{7.2}\selectfont\itshape, text=ovInk!80, inner sep=0pt, text height=4.3pt, text depth=1.3pt},
]

\node[head] at (0.22,5.29) {{\fontsize{8}{9.6}\selectfont\bfseries\color{ovBlue}Frozen $\pi_0$}\enspace
  {\color{ovInk!82}labels its own answers, no verifier}};
\node[head] at (8.87,5.29) {{\fontsize{8}{9.6}\selectfont\bfseries\color{ovViolet}Student $\pi_\theta$}%
  {\color{ovInk!82}${}=\pi_0$ + LoRA, trained on the four losses together}};
\fill[ovBlue!5, rounded corners=4pt] (0,2.65) rectangle (7.7,5.05);
\fill[ovBlue!5, rounded corners=4pt] (0,0) rectangle (7.7,2.4);
\fill[ovViolet!6, rounded corners=4pt] (8.65,0) rectangle (17,5.05);
\draw[ovViolet!22, line width=0.4pt] (8.87,2.525) -- (12.23,2.525);
\fill[ovViolet!11, rounded corners=3pt] (12.35,1.86) rectangle (16.8,4.225);
\draw[ovViolet!55, line width=0.6pt] (12.49,3.975) -- (12.49,2.12);
\foreach \y in {3.975, 3.45, 2.925, 2.12}
  \fill[ovViolet] (12.49,\y) circle (1.5pt);
\node[title] at (0.22,4.7) {\textbf{Skip or think?}\enspace{\color{ovBlue}$q(x)$}};
\node[title] at (0.22,2.05) {\textbf{Continue or stop?}\enspace{\color{ovBlue}$c_{j^\star}$}};
\node[title] at (8.87,4.7) {\textbf{Learning when to think}};
\node[title] at (8.87,2.05) {\textbf{Learning when to stop}};

\node[note, text=ovTeal, anchor=west] at (0.22,3.92) {no think};
\node[note, text=ovAmberD, anchor=west] at (0.22,3.22) {think};
\foreach \h [count=\i] in {0.23,0.54,0.4,0.19,0.08}
  \fill[ovTeal!60, rounded corners=0.7pt] ({1.35+0.35*(\i-1)},3.8) rectangle ++(0.26,\h);
\foreach \h [count=\i] in {0.06,0.08,0.12,0.55,0.07}
  \fill[ovAmber!80, rounded corners=0.7pt] ({1.35+0.35*(\i-1)},3.1) rectangle ++(0.26,\h);
\draw[ovTeal, line width=0.6pt] (1.27,3.8) -- (3.09,3.8);
\draw[ovAmberD, line width=0.6pt] (1.27,3.1) -- (3.09,3.1);
\node[note, anchor=north] at (2.18,3.06) {answers};
\draw[ovInk!45, line width=0.5pt, line cap=round] (3.27,3.8) -- (3.27,3.1) (3.21,3.8) -- (3.33,3.8) (3.21,3.1) -- (3.33,3.1);
\node[anchor=west, inner sep=2pt] at (3.33,3.45) {$\hat D_{\mathrm{KL}}(x)$};
\begin{scope}[shift={(4.75,3.05)}]
  \draw[axis, line width=0.5pt] (0,1.12) -- (0,0) -- (2.1,0);
  \node[note, anchor=west] at (2.1,0) {$\hat D_{\mathrm{KL}}$};
  \node[note, anchor=east] at (0,1.0) {$q$};
  \draw[ovMute!55, line width=0.4pt] (1.0,0) -- (1.0,1.0);
  \node[note, anchor=north] at (1.0,0) {$\tau$};
  \draw[ovBlue, line width=1.1pt, domain=0:2.0, samples=90] plot (\x,{0.9/(1+exp((\x-1.0)/0.13))});
  \filldraw[fill=ovTeal, draw=white, line width=0.6pt] (0.26,0.897) circle (2pt);
  \node[note, text=ovTeal, anchor=south west] at (0.30,0.94) {easy};
  \filldraw[fill=ovAmberD, draw=white, line width=0.6pt] (1.73,0.003) circle (2pt);
  \node[note, text=ovAmberD, anchor=south] at (1.73,0.08) {hard};
\end{scope}

\node[anchor=west, inner sep=1pt] at (0.22,1.62) {$D_{c_j}$};
\begin{scope}[xshift=0.1cm]
\fill[ovTeal!12] (4.62,0.96) rectangle (7.02,1.25);
\node[note, text=ovTeal, anchor=south east] at (7.02,1.27) {settled};
\draw[ovBlue!45, line width=0.5pt] (0.6,1.25) -- (7.02,1.25);
\node[anchor=west, inner sep=1pt, text=ovBlue] at (7.04,1.25) {$\tau_e$};
\draw[ovBlue!70, line width=0.65pt] plot[smooth, tension=0.55] coordinates
  {(1.38,1.76) (2.19,1.6) (3.0,1.15) (3.81,1.45) (4.62,1.1) (5.43,1.07) (6.24,1.05)};
\foreach \x/\y in {1.38/1.76, 2.19/1.6, 3.0/1.15, 3.81/1.45}
  \filldraw[fill=white, draw=ovBlue, line width=0.5pt] (\x,\y) circle (1.45pt);
\foreach \x/\y in {4.62/1.1, 5.43/1.07, 6.24/1.05}
  \fill[ovTeal] (\x,\y) circle (1.6pt);
\ovThinking{0.6}{0.62}{sentlo}{ovInk!55}
\node[note, text=ovInk!75, anchor=west] at (0.55,0.33) {prompt:\enspace\textit{Solve} $2x+1=7$.};
\fill[ovBlue] (4.62,0.58) -- (4.55,0.47) -- (4.69,0.47) -- cycle;
\node[anchor=north, inner sep=1pt, text=ovBlue] at (4.62,0.45) {$c_{j^\star}$};
\end{scope}

\ovChev{8.175}{3.45}{ovBlue}{0/35, 1/65, 2/100}
\node[anchor=south, inner sep=1.5pt, text=ovBlue] at (8.175,3.57) {$q(x)$};
\ovChev{8.175}{0.77}{ovBlue}{0/35, 1/65, 2/100}
\node[anchor=south, inner sep=1.5pt, text=ovBlue] at (8.175,0.89) {$c_{j^\star}$};

\begin{scope}[xshift=-0.4cm, yshift=-0.15cm]
\draw[fill=white, draw=ovInk!45, line width=0.45pt, rounded corners=1.6pt]
  (9.5,3.55) -- (9.47,3.45) -- (9.61,3.55) -- (9.98,3.55) -- (9.98,3.9) -- (9.4,3.9) -- (9.4,3.55) -- cycle;
\foreach \y/\b in {3.81/9.89, 3.725/9.84, 3.64/9.72}
  \draw[ovMute!80, line width=0.55pt] (9.49,\y) -- (\b,\y);
\node[note, anchor=north] at (9.69,3.42) {prompt};
\end{scope}
\fill[ovTeal!20, rounded corners=1.4pt] (9.92,3.81) rectangle (11.10,4.14);
\node[note, text=ovTeal!85!black] at (10.51,3.975) {no think};
\foreach \k in {0,...,3}
  \draw[sent] ({9.95+0.2975*\k},2.795) rectangle ++(0.2475,0.26);
\node[dans] at (11.17,3.975) {answer};
\node[tans] at (11.17,2.925) {answer};
\node[loss] at (12.62,3.975) {\ovL{fast}{distill answers after thinking}};
\node[loss] at (12.62,3.45) {\ovL{route}{skip with probability $q(x)$}};
\node[loss] at (12.62,2.925) {\ovL{slow}{keep the thinking close to $\pi_0$}};

\node[note, text=ovViolet, anchor=west] at (8.88,1.69) {stop probability};
\foreach \x/\p in {10.13/0.06, 10.94/0.09, 11.75/0.12, 12.56/0.15, 13.37/0.9} {%
  \fill[ovViolet!20, rounded corners=0.8pt] (\x-0.085,0.98) rectangle ++(0.17,0.52);
  \fill[ovViolet!85, rounded corners=0.8pt] (\x-0.085,0.98) rectangle ++(0.17,0.52*\p);}
\node[note, text=ovViolet, anchor=west] at (13.50,1.26) {stop at $c_{j^\star}$};
\node[note, text=ovTeal, anchor=north] at (14.585,0.58) {saved};
\ovThinking{9.35}{0.62}{sentgh}{ovMute!80}
\node[loss, anchor=base west] at (12.62,2.05) {\ovL{stop}{think until $c_{j^\star}$, then stop}};
\end{tikzpicture}

%% file: sections/experiments.tex
\section{Experiments}
\label{sec:experiments}

\subsection{Setup}
\label{sec:exp_setup}

\paragraph{Model and data.}
The base model is Qwen3-8B \citep{yang2025qwen3}, and the student is Qwen3-8B with a LoRA adapter.
We train one student on four domains: mathematics, code, science with multiple-choice answers, and function calling.
Each domain has four difficulty tiers, E, M, H, and X from the easiest to the hardest, of \nTrainPerTier{} training
problems each, \nTrainAll{} in total, drawn from public training sets (Appendix~\ref{app:data}).
Validation and signal sets of 50 and 100 problems per tier are held out from the training problems.

\paragraph{Test sets.}
We evaluate on \nEvalSets{} test sets with \nEvalProblems{} problems (Appendix~\ref{app:test}).
Mathematics uses GSM8K \citep{cobbe2021gsm8k}, MATH-500 \citep{lightman2024verify}, Minerva Math
\citep{lewkowycz2022minerva}, OlympiadBench \citep{he2024olympiadbench}, AMC23 \citep{maa2023amc}, AIME24
\citep{maa2024aime}, and AIME25 \citep{zhang2025aime25}.
Code uses HumanEval+ and MBPP+ \citep{liu2023evalplus}, and LiveCodeBench \citep{jain2025livecodebench}.
Science uses ARC-Easy and ARC-Challenge \citep{clark2018arc}, held-out STEM questions of MMLU-Pro
\citep{wang2024mmlupro} and SuperGPQA \citep{du2025supergpqa}, and GPQA Diamond \citep{rein2023gpqa}.
Function calling uses nine of the single-turn categories of BFCL v3 \citep{patil2025bfcl} and held-out conversations of
APIGen-MT \citep{prabhakar2025apigenmt}, in which the model makes the next call.
We assign each test set, or each difficulty level of MATH-500 and LiveCodeBench, to one of the four tiers.

\paragraph{Protocol.}
By default, every model generates from a plain chat prompt with nothing prefilled, at temperature 0.6, top-$p$ 0.95,
top-$k$ 20, and up to 32{,}768 tokens, with 2 to 16 samples per problem, more on the smaller sets.
Baselines that prescribe their own prompt or decoding follow it (Appendix~\ref{app:baselines}).
Mathematics is graded by the equivalence of the boxed answer, code by unit tests, science by the boxed letter, and
function calling by the checker of BFCL.
We report accuracy, its paired difference from thinking mode, the mean number of generated tokens per problem, and the
share of samples without thinking, weighting every problem equally.
We also time single requests on 100 problems per tier with vLLM \citep{kwon2023vllm} on one A100 GPU, from the
request to the first answer token and to the end of the response.

\paragraph{Multi-turn setup.}
The multi-turn results come from a second student, trained like the first except that, in every round, 48 of the
\nPerDomainRound{} function-calling problems are replaced by steps of tool-use dialogues and up to 40 of the code
problems by turns of code written with execution feedback.
The student itself plays these dialogues in every round, on training scenarios of BFCL multi-turn and $\tau^2$-bench
and on training problems of code, and $\pi_0$ labels each step as it labels a single-turn problem
(Appendix~\ref{app:data}).
The tests use the other half of the BFCL multi-turn scenarios, the test split of $\tau^2$-bench with Gemini 3.5 Flash
as the simulated user and the judges, and LiveCodeBench and HumanEval+/MBPP+ with up to three turns, each later turn
given the result of a failed test (Appendix~\ref{app:test}).

\paragraph{Implementation.}
The LoRA adapter has rank 64 and $\alpha=128$ on all attention and MLP projections and is trained with AdamW for 12
rounds, each with \nPerDomainRound{} prompts per domain and \nStepsPerRound{} optimizer steps.
The learning rate warms up over 16 steps to $5\times10^{-5}$ and decays by a cosine to $1\times10^{-5}$ at step 32,
where it stays, since without the decay the thinking grows back (Appendix~\ref{app:lr}).
All results of \method{} come from the snapshot after six rounds.
For each prompt, $\pi_0$ samples two thinkings and two responses without thinking, and the student one thinking and
two responses without thinking.
The stopping label uses up to $J=20$ checkpoints on the first closed thinking of $\pi_0$.
The threshold $\tau$ is 56 in mathematics and 2.5 in function calling, and code and science set it so that their
labels skip the same share of the problems that need thinking as in mathematics, all with $s=\tau/16$.
Function calling sets $\lambda=0$, since its thinkings are short.
Appendices~\ref{app:guards} and~\ref{app:hparams} give the auxiliary loss, the other hyperparameters, and the
calibration of the thresholds.

\input{tables/tab_main}

\paragraph{Baselines.}
Every baseline runs under the same protocol and is paired with thinking mode on the same problems
(Appendix~\ref{app:baselines}).
\begin{itemize}[leftmargin=*]
  \item \textbf{Modes}: thinking mode, the reference for all comparisons, and no-think mode with the official
  no-think template of Qwen3-8B.
  \item \textbf{Thinking budget} \citep{yang2025qwen3}: thinking mode with the thinking cut at a budget of 1k to 16k
  tokens and closed by the early-stop text of Qwen3, after which the model answers.
  \item \textbf{Mid-Think} \citep{yang2026midthink}: a prompt that leaves the thinking block empty and opens a
  reasoning block with ``Okay'', so that the model reasons at a medium length on every problem before it answers.
  \item \textbf{NoWait} \citep{wang2025nowait}: thinking mode with reflection words such as ``Wait'' and ``Hmm''
  banned inside the thinking.
  \item \textbf{DEER} \citep{yang2025deer}: an exit from the thinking once a trial answer is confident, with the
  authors' implementation at the thresholds 0.90, 0.95, and 0.98, on mathematics and science, whose answers are
  boxed. \Cref{tab:main} shows 0.98, the most accurate.
  \item \textbf{DART} \citep{lee2026dart}: a router that samples two drafts without thinking, returns the first when
  their answers agree, and otherwise thinks under a budget. We follow the released code, which tries fixed budgets of
  1k and then 2k tokens, whereas the paper predicts the budget from the entropy of the drafts.
  \item \textbf{Trained models}, from their released weights: CRISP-Qwen3-8B \citep{sang2026crisp}, which shortens
  the thinking by iterative self-distillation, InfoDensity-Qwen3-8B \citep{wei2026infodensity}, trained by
  reinforcement learning to write short and informative thinkings, L1-Qwen3-8B-Max \citep{aggarwal2025l1}, trained
  by reinforcement learning to stay within a token budget given in the prompt, which we set to 2k or 4k, TERMINATOR
  \citep{nagle2026terminator}, which adds to the frozen Qwen3-8B a predictor that ends the thinking once it predicts
  that the final answer has already appeared, and HiPO-8B \citep{deng2025hipo}, which decides by itself whether to
  think.
\end{itemize}

\input{tables/tab_difficulty}
\input{tables/tab_latency}
\input{tables/tab_multiturn}
\input{tables/tab_ablation}

\subsection{Main Results}
\label{sec:exp_main}

\paragraph{Accuracy and tokens.}
\Cref{tab:main} reports the paired differences against thinking mode.
\method{} generates 40\% fewer tokens than thinking mode at nearly the same accuracy, while the other methods within
one point of it save at most 27\% and those that save as much as \method{} lose 1.2 to 6.7 points.
It is also the only method that, in every domain, stays within one point of thinking mode and generates more than 30\%
fewer tokens (34\% to 52\% fewer at a loss of 0.33 to 0.90 points).
\Cref{fig:front} plots the same paired differences over all test sets, with the thinking budgets and the budgets of
L1-Max as curves, and compares \method{} in each domain with the method within one point of thinking mode that saves
the most tokens there.
The thinking budgets that stay within one point of thinking mode save at most 15\% of the tokens in any domain, every
budget of L1-Max loses more than one point, and DEER stays within one point only in mathematics, where it saves 21\%
to 26\%.
The saving comes from one rule that \method{} learns from the teacher: end the thinking once further thinking no
longer changes the teacher's answers, which on some problems means skipping it.
In function calling, where the thinking is short, \method{} skips the thinking on half of the samples and halves the
tokens, while TERMINATOR and CRISP, which always think, change the tokens by $-8\%$ and $+8\%$.
In code and science, where \method{} rarely skips the thinking, the saving comes from ending it early
(\cref{sec:exp_analysis}).
Appendix~\ref{app:base2} repeats the comparison with a second base model, Qwen3.5-9B.

\paragraph{Supervision.}
\method{} learns from the model itself, so neither its training targets nor its inference needs reference answers
or a stronger model, and grading is used only to calibrate its thresholds (Appendix~\ref{app:hparams}).
Every trained baseline except CRISP uses one of the two (marked in \cref{tab:main}): InfoDensity, L1-Max, and HiPO-8B
reward correct answers, and TERMINATOR and HiPO-8B build part of their training data with a stronger model.
CRISP, which uses neither, saves 14\% of the tokens at a loss of 0.41 points, against 40\% at a loss of 0.52 points
for \method{}.

\paragraph{Allocation by difficulty.}
\method{} spends its thinking where the problem needs it (\cref{tab:difficulty}), with tiers that come from the test
sets alone.
Over all domains, both the saving and the share of samples without thinking rise toward the easier tiers.
The saving goes from 36\% on the hardest tier to 55\% on the easiest, and the share of samples without thinking from
9\% and 12\% on the two hardest tiers to 30\% and 40\% on the two easiest.
The trend is clearest in the tokens of mathematics, where the saving goes from 32\% to 70\%, and
Appendix~\ref{app:tiers} breaks down every domain.

\paragraph{Latency.}
At the same decoding speed, \method{} shortens the wait for the answer by more than 30\% on every tier
(\cref{tab:latency}).
The saving rises toward easier problems, from 34\% on the hardest tier to 54\% on the easiest, where the wait drops
from 24.9 to 11.5 seconds, less than half.

\subsection{Multi-turn Agents}
\label{sec:exp_multiturn}

In a dialogue, \method{} decides at every step whether to think and when to stop, with the dialogue so far as its
prompt.
\Cref{tab:multiturn} compares it with the two modes and with CRISP, InfoDensity, and TERMINATOR on four tests, under
the multi-turn setup of \cref{sec:exp_setup}.
Code with execution feedback is tested on LiveCodeBench \citep{jain2025livecodebench} and HumanEval+/MBPP+
\citep{liu2023evalplus}, tool use on $\tau^2$-bench \citep{barres2026tau2} and BFCL multi-turn
\citep{patil2025bfcl}.

\paragraph{Accuracy and thinking tokens.}
\method{} is the only method that saves more than 20\% of the thinking tokens on every test while staying within
3 points of thinking mode (\cref{tab:multiturn}).
Its saving carries over to dialogues: it saves 23\% to 35\% of the thinking tokens and loses at most 2.9 points.
CRISP stays within 1.5 points, but it saves at most 11\% and spends 15\% more on BFCL multi-turn.
InfoDensity saves more, 41\% to 55\%, but it loses 3.8 to 6.2 points on three of the four tests.
TERMINATOR reaches a similar balance on average over the four tests: both are 1.8 points below thinking mode, and
TERMINATOR saves 30\% of the thinking tokens against 26\% for \method{}.
It builds part of its training data with a stronger model, however, while \method{} learns from the model itself.

\paragraph{Allocation by difficulty in dialogues.}
We split LiveCodeBench by its official levels, and BFCL multi-turn by turns and $\tau^2$-bench by tasks into quarters
by the thinking length of thinking mode, ranked on one sample and measured on the others.
HumanEval+/MBPP+ is left out, as it has no levels and over 90\% of its dialogues end after the first turn.
As on single-turn problems, \method{} skips the thinking more often as the problems get easier: from the hardest
quarter to the easiest, the share of its steps without thinking is 9.9\%, 12.0\%, 12.7\%, and 13.2\% in BFCL
multi-turn and 5.7\%, 6.7\%, 7.7\%, and 9.8\% in $\tau^2$-bench.
Its saving of thinking tokens depends less on difficulty than on single-turn problems and stays between 13\% and 28\%
at every level.

\subsection{Analysis and Ablations}
\label{sec:exp_analysis}

\paragraph{Both labels track accuracy without a grader.}
We check the labels against graded answers, which the labels never use, on the samples of $\pi_0$ that calibrate the
thresholds (Appendix~\ref{app:hparams}).
The summed divergence $\hat D(x)$ of \cref{eq:divhat} separates the problems on which thinking raises the accuracy of
$\pi_0$ by more than 10 points from the others, with an AUROC of 0.89 in mathematics, 0.85 in function calling, 0.79
in science, and 0.74 in code.
Every token of the answer counts: in mathematics and science, the divergence over the final answer alone reaches only
0.80 and 0.76.
For the stopping label, we cut the thinkings of $\pi_0$ that end in a correct answer at fixed fractions of their length,
close them, and grade the answer that follows.
A low truncation divergence $D_c$ predicts that this answer is still correct, with an AUROC of 0.79 in mathematics,
0.87 in code, and 0.61 in science.

\paragraph{The thinking stops early.}
When \method{} thinks, its mean thinking length is 39\% below that of thinking mode on the same problems (38\% in
mathematics, 35\% in code, 42\% in science, and 18\% in function calling), and 91\% of its thinkings are shorter than
the mean thinking of thinking mode on the same problem.
In code and science, where it rarely skips the thinking, this shortening accounts for the saving in \cref{tab:main},
while in mathematics and function calling, skipping adds to it.

\paragraph{Each loss has its own role.}
\Cref{tab:ablation} removes one loss at a time and trains and tests each variant like \method{}.
The route loss ($\mathcal{L}_{\mathrm{route}}$) teaches the student when to skip the thinking: without it, the student
never skips and saves 22\% of the tokens instead of 40\%, and function calling saves only 3\%.
The survival loss ($\mathcal{L}_{\mathrm{stop}}$) teaches it when to end the thinking: without it, the student skips
about as often as \method{} but saves only 9\%, and code and science save only 4\% and 3\%.
Distilling the answers given after thinking ($\mathcal{L}_{\mathrm{fast}}$) raises the accuracy: without it, the
student still saves 41\% but loses 0.73 points instead of 0.52.
The extra loss comes from mathematics and function calling, the two domains in which the student often skips the
thinking.

%% file: tables/tab_main.tex
\begin{table*}[t]
\centering
\caption{\textbf{Among the methods within one point of thinking mode, \method{} saves the most tokens overall.} The first row
gives the accuracy (\%) and mean tokens per problem of thinking mode, and the other rows the difference in accuracy
($\Delta$Acc, points), the change in tokens ($\Delta$Tok), and the share of samples without thinking (NT). Other
budgets and DEER thresholds are in \cref{tab:budget}. \textcolor{tabMute}{Gray}: more than one point below thinking
mode in that domain. \textcolor{tabSave}{Amber}: $\Delta$Tok $< -30\%$ within one point. \textbf{Bold}: the largest
saving among the methods within one point. $^\dagger$Mathematics and science only. $^\ddagger$Trained with reference
answers. $^\S$Trained with data from a stronger model.}
\label{tab:main}
\footnotesize
\setlength{\tabcolsep}{4pt}
\begin{tabular}{@{}l rr rr rr rr rrr@{}}
\toprule
\multirow{2}{*}{Method} & \multicolumn{2}{c}{Math} & \multicolumn{2}{c}{Code} & \multicolumn{2}{c}{Science}
  & \multicolumn{2}{c}{Function calling} & \multicolumn{3}{c}{All} \\
\cmidrule(lr){2-3}\cmidrule(lr){4-5}\cmidrule(lr){6-7}\cmidrule(lr){8-9}\cmidrule(l){10-12}
 & $\Delta$Acc & $\Delta$Tok & $\Delta$Acc & $\Delta$Tok & $\Delta$Acc & $\Delta$Tok & $\Delta$Acc & $\Delta$Tok
 & $\Delta$Acc & $\Delta$Tok & NT \\
\midrule
Thinking mode & \textit{84.9} & \textit{5{,}858} & \textit{70.5} & \textit{7{,}822} & \textit{78.5} & \textit{4{,}962}
  & \textit{84.3} & \textit{472} & \textit{81.2} & \textit{4{,}214} & $0.00$ \\
No-think mode & \textcolor{tabMute}{$-8.52$} & \textcolor{tabMute}{$-79\%$} & \textcolor{tabMute}{$-14.76$}
  & \textcolor{tabMute}{$-92\%$} & \textcolor{tabMute}{$-7.01$} & \textcolor{tabMute}{$-79\%$}
  & \textcolor{tabMute}{$-1.87$} & \textcolor{tabMute}{$-88\%$} & \textcolor{tabMute}{$-6.66$}
  & \textcolor{tabMute}{$-81\%$} & $1.00$ \\
\midrule
Thinking budget 8k & \textcolor{tabMute}{$-1.56$} & \textcolor{tabMute}{$-25\%$} & \textcolor{tabMute}{$-2.21$}
  & \textcolor{tabMute}{$-35\%$} & \textcolor{tabMute}{$-1.16$} & \textcolor{tabMute}{$-21\%$} & $+0.05$ & $-4\%$
  & \textcolor{tabMute}{$-1.02$} & \textcolor{tabMute}{$-24\%$} & $0.00$ \\
Thinking budget 4k & \textcolor{tabMute}{$-3.33$} & \textcolor{tabMute}{$-43\%$} & \textcolor{tabMute}{$-4.75$}
  & \textcolor{tabMute}{$-50\%$} & \textcolor{tabMute}{$-2.03$} & \textcolor{tabMute}{$-41\%$} & $+0.06$ & $-5\%$
  & \textcolor{tabMute}{$-2.04$} & \textcolor{tabMute}{$-42\%$} & $0.00$ \\
Mid-Think & \textcolor{tabMute}{$-4.38$} & \textcolor{tabMute}{$-62\%$} & \textcolor{tabMute}{$-9.42$}
  & \textcolor{tabMute}{$-72\%$} & \textcolor{tabMute}{$-5.57$} & \textcolor{tabMute}{$-68\%$}
  & \textcolor{tabMute}{$-2.15$} & \textcolor{tabMute}{$-40\%$} & \textcolor{tabMute}{$-4.63$}
  & \textcolor{tabMute}{$-66\%$} & $0.00$ \\
NoWait & \textcolor{tabMute}{$-1.52$} & \textcolor{tabMute}{$-32\%$} & \textcolor{tabMute}{$-3.90$}
  & \textcolor{tabMute}{$-21\%$} & \textcolor{tabMute}{$-1.12$} & \textcolor{tabMute}{$-26\%$}
  & \textcolor{tabMute}{$-1.23$} & \textcolor{tabMute}{$-30\%$} & \textcolor{tabMute}{$-1.50$}
  & \textcolor{tabMute}{$-28\%$} & $0.00$ \\
DEER & $-0.46$ & $-21\%$ & -- & -- & \textcolor{tabMute}{$-2.09$} & \textcolor{tabMute}{$-33\%$} & -- & --
  & \textcolor{tabMute}{$-1.40^\dagger$} & \textcolor{tabMute}{$-28\%^\dagger$} & $0.00$ \\
DART & \textcolor{tabMute}{$-8.67$} & \textcolor{tabMute}{$+8\%$} & \textcolor{tabMute}{$-12.61$}
  & \textcolor{tabMute}{$-32\%$} & \textcolor{tabMute}{$-7.07$} & \textcolor{tabMute}{$+17\%$}
  & \textcolor{tabMute}{$-1.29$} & \textcolor{tabMute}{$-68\%$} & \textcolor{tabMute}{$-6.39$}
  & \textcolor{tabMute}{$+3\%$} & $0.90$ \\
\midrule
CRISP & $-0.38$ & $-18\%$ & $-0.90$ & $-7\%$ & $-0.34$ & $-14\%$ & $-0.38$ & $+8\%$ & $-0.41$ & $-14\%$ & $0.00$ \\
InfoDensity$^\ddagger$ & \textcolor{tabMute}{$-1.71$} & \textcolor{tabMute}{$-61\%$} & \textcolor{tabMute}{$-2.55$}
  & \textcolor{tabMute}{$-44\%$} & \textcolor{tabMute}{$-1.16$} & \textcolor{tabMute}{$-56\%$} & $-0.36$
  & \textcolor{tabSave}{$-35\%$} & \textcolor{tabMute}{$-1.21$} & \textcolor{tabMute}{$-55\%$} & $0.00$ \\
L1-Max 4k$^\ddagger$ & \textcolor{tabMute}{$-4.17$} & \textcolor{tabMute}{$-49\%$} & \textcolor{tabMute}{$-5.88$}
  & \textcolor{tabMute}{$-70\%$} & \textcolor{tabMute}{$-5.22$} & \textcolor{tabMute}{$-29\%$}
  & \textcolor{tabMute}{$-1.55$} & \textcolor{tabMute}{$+39\%$} & \textcolor{tabMute}{$-3.98$}
  & \textcolor{tabMute}{$-41\%$} & $0.00$ \\
TERMINATOR$^\S$ & $-0.10$ & \textcolor{tabSave}{\boldmath$-45\%$} & $-0.62$ & $-12\%$ & $-0.37$ & $-19\%$ & $+0.03$
  & $-8\%$ & $-0.21$ & $-27\%$ & $0.00$ \\
HiPO-8B$^{\ddagger\S}$ & $-0.46$ & $-21\%$ & \textcolor{tabMute}{$-4.58$} & \textcolor{tabMute}{$-22\%$}
  & \textcolor{tabMute}{$-10.47$} & \textcolor{tabMute}{$-15\%$} & \textcolor{tabMute}{$-17.74$}
  & \textcolor{tabMute}{$+93\%$} & \textcolor{tabMute}{$-9.24$} & \textcolor{tabMute}{$-15\%$} & $0.68$ \\
\midrule
\rowcolor{tabAda}
\multicolumn{1}{@{}>{\columncolor{tabAda}[0pt][\tabcolsep]}l}{\method{} (ours)}
  & $-0.33$ & \textcolor{tabSave}{$-42\%$} & $-0.90$ & \textcolor{tabSave}{\boldmath$-34\%$} & $-0.71$
  & \textcolor{tabSave}{\boldmath$-39\%$} & $-0.34$ & \textcolor{tabSave}{\boldmath$-52\%$} & $-0.52$
  & \textcolor{tabSave}{\boldmath$-40\%$} & \multicolumn{1}{>{\columncolor{tabAda}[\tabcolsep][0pt]}r@{}}{$0.25$} \\
\bottomrule
\end{tabular}
\end{table*}

%% file: tables/tab_difficulty.tex
\begin{table}[t]
\centering
\caption{\textbf{Over all domains, \method{} skips the thinking most often and saves the most tokens on the easiest
tier.} Change in tokens against thinking mode ($\Delta$Tok) and share of samples without thinking over all domains
(NT) by the difficulty tiers of the test sets, from E (easiest) to X (hardest). The shading of All and NT grows with
the value.}
\label{tab:difficulty}
\newcommand{\tiershade}[2]{\cellcolor{tabAdaInk!#1}#2}
\newcommand{\tiershadelast}[2]{\multicolumn{1}{>{\columncolor{tabAdaInk!#1}[\tabcolsep][0pt]}c@{}}{#2}}
\footnotesize
\setlength{\tabcolsep}{3pt}
\begin{tabular}{@{}c cccc@{\hspace{7pt}}c c@{}}
\toprule
\multirow{2}{*}{Tier} & \multicolumn{5}{c}{$\Delta$Tok} & \multirow{2}{*}{NT} \\
\cmidrule(lr){2-6}
 & Math & Code & Science & Function calling & All & \\
\midrule
E & $-70\%$ & $-36\%$ & $-27\%$ & $-62\%$ & \tiershade{55}{$-55\%$} & \tiershadelast{40}{$0.40$} \\
M & $-54\%$ & $-32\%$ & $-30\%$ & $-49\%$ & \tiershade{39}{$-39\%$} & \tiershadelast{30}{$0.30$} \\
H & $-42\%$ & $-29\%$ & $-40\%$ & $-45\%$ & \tiershade{39}{$-39\%$} & \tiershadelast{9}{$0.09$} \\
X & $-32\%$ & $-34\%$ & $-40\%$ & $-54\%$ & \tiershade{36}{$-36\%$} & \tiershadelast{12}{$0.12$} \\
\bottomrule
\end{tabular}
\end{table}

%% file: tables/tab_latency.tex
\begin{table}[t]
\centering
\caption{\textbf{\method{} halves the wait on easy problems.} Mean seconds per request to the first answer token and
to the end of the response, on 100 problems per tier, 25 from each domain, served one at a time with vLLM on one A100
GPU. $\Delta$: the change relative to thinking mode, shaded by its size.}
\label{tab:latency}
\footnotesize
\newcommand{\latshade}[2]{\cellcolor{tabAdaInk!#1}#2}
\newcommand{\latshadelast}[2]{\multicolumn{1}{>{\columncolor{tabAdaInk!#1}[\tabcolsep][0pt]}r@{}}{#2}}
\setlength{\tabcolsep}{2.5pt}                           %
\begin{tabular}{@{}c rrr rrr@{}}
\toprule
\multirow{2}{*}{Tier} & \multicolumn{3}{c}{First answer token} & \multicolumn{3}{c@{}}{End of response} \\
\cmidrule(lr){2-4}\cmidrule(l){5-7}
 & Thinking & \method{} & $\Delta$ & Thinking & \method{} & \multicolumn{1}{r@{}}{$\Delta$} \\
\midrule
E & 24.9 & 11.5 & \latshade{54}{$-54\%$} & 27.9 & 14.2 & \latshadelast{49}{$-49\%$} \\
M & 29.6 & 19.2 & \latshade{35}{$-35\%$} & 34.3 & 22.8 & \latshadelast{34}{$-34\%$} \\
H & 97.5 & 61.5 & \latshade{37}{$-37\%$} & 105.3 & 67.9 & \latshadelast{36}{$-36\%$} \\
X & 145.5 & 96.7 & \latshade{34}{$-34\%$} & 155.0 & 107.8 & \latshadelast{30}{$-30\%$} \\
\midrule
All & 74.4 & 47.2 & \latshade{36}{$-36\%$} & 80.6 & 53.2 & \latshadelast{34}{$-34\%$} \\
\bottomrule
\end{tabular}
\end{table}

%% file: tables/tab_multiturn.tex
\begin{table*}[t]
\centering
\caption{\textbf{Only \method{} saves more than 20\% of the thinking tokens on every test while staying within 3 points
of thinking mode.} The first row gives the success rate (\%), the thinking tokens per
dialogue, and the share of steps without thinking (NT) of thinking mode, and the other rows the difference in success
rate ($\Delta$Acc, points), the change in thinking tokens ($\Delta$Think), and NT. \textcolor{tabMute}{Gray}: more
than 3 points below thinking mode on that test. \textcolor{tabSave}{Amber}: $\Delta$Think $< -20\%$ within 3 points.
$^\ddagger$Trained with reference answers. $^\S$Trained with data from a stronger model.}
\label{tab:multiturn}
\footnotesize
\setlength{\tabcolsep}{4pt}
\newcommand{\colhd}[1]{\multicolumn{1}{c}{#1}}
\newcommand{\tmute}[1]{\textcolor{tabMute}{#1}}
\newcommand{\tsave}[1]{\textcolor{tabSave}{#1}}
\newcolumntype{N}[1]{>{\setbox0=\hbox{#1}\hbox to\wd0\bgroup\hfil}c<{\egroup}}
\begin{tabular}{@{}l N{$-0.0$}N{$-100\%$}N{$0.00$} N{$-00.0$}N{$-100\%$}N{$0.00$} N{$-00.0$}N{$-100\%$}N{$0.00$}
  N{$-00.0$}N{$-100\%$}N{$0.00$}@{}}
\toprule
 & \multicolumn{6}{c}{Code with feedback} & \multicolumn{6}{c@{}}{Tool use} \\
\cmidrule(lr){2-7}\cmidrule(l){8-13}
Method & \multicolumn{3}{c}{HumanEval+/MBPP+} & \multicolumn{3}{c}{LiveCodeBench} & \multicolumn{3}{c}{$\tau^2$-bench}
  & \multicolumn{3}{c@{}}{BFCL multi-turn} \\
\cmidrule(lr){2-4}\cmidrule(lr){5-7}\cmidrule(lr){8-10}\cmidrule(l){11-13}
 & \colhd{$\Delta$Acc} & \colhd{$\Delta$Think} & \colhd{NT} & \colhd{$\Delta$Acc} & \colhd{$\Delta$Think} & \colhd{NT}
 & \colhd{$\Delta$Acc} & \colhd{$\Delta$Think} & \colhd{NT} & \colhd{$\Delta$Acc} & \colhd{$\Delta$Think}
 & \multicolumn{1}{c@{}}{NT} \\
\midrule
Thinking mode & \textit{83.8} & \textit{4{,}242} & $0.00$ & \textit{53.9} & \textit{21{,}214} & $0.00$
  & \textit{43.0} & \textit{7{,}246} & $0.00$ & \textit{37.9} & \textit{4{,}158} & $0.04$ \\
No-think mode & \tmute{$-7.1$} & \tmute{$-100\%$} & \tmute{$1.00$} & \tmute{$-26.3$} & \tmute{$-100\%$}
  & \tmute{$1.00$} & \tmute{$-19.5$} & \tmute{$-100\%$} & \tmute{$1.00$} & \tmute{$-22.4$} & \tmute{$-100\%$}
  & \tmute{$1.00$} \\
\midrule
CRISP & $-0.1$ & $-6\%$ & $0.00$ & $0.0$ & $-3\%$ & $0.00$ & $-1.5$ & $-11\%$ & $0.00$ & $+0.2$ & $+15\%$ & $0.03$ \\
InfoDensity$^\ddagger$ & $-0.8$ & \tsave{$-55\%$} & $0.00$ & \tmute{$-5.0$} & \tmute{$-41\%$} & \tmute{$0.00$}
  & \tmute{$-6.2$} & \tmute{$-44\%$} & \tmute{$0.00$} & \tmute{$-3.8$} & \tmute{$-44\%$} & \tmute{$0.06$} \\
TERMINATOR$^\S$ & $-1.2$ & \tsave{$-52\%$} & $0.00$ & $-1.0$ & \tsave{$-33\%$} & $0.00$ & $-0.2$ & $-1\%$ & $0.00$
  & \tmute{$-4.6$} & \tmute{$-35\%$} & \tmute{$0.22$} \\
\midrule
\rowcolor{tabAda}
\multicolumn{1}{@{}>{\columncolor{tabAda}[0pt][\tabcolsep]}l}{\method{} (ours)}
  & $0.0$ & \tsave{$-35\%$} & $0.00$ & $-2.2$ & \tsave{$-24\%$} & $0.00$ & $-2.2$ & \tsave{$-23\%$} & $0.07$
  & $-2.9$ & \tsave{$-23\%$} & \multicolumn{1}{>{\columncolor{tabAda}[\tabcolsep][0pt]}c@{}}{$0.12$} \\
\bottomrule
\end{tabular}
\end{table*}

%% file: tables/tab_ablation.tex
\begin{table}[t]
\centering
\caption{\textbf{The saving needs both $\mathcal{L}_{\mathrm{route}}$ and $\mathcal{L}_{\mathrm{stop}}$, and
$\mathcal{L}_{\mathrm{fast}}$ raises the accuracy.} Ablations, each trained and tested like \method{}, against
thinking mode on all test problems, as in \cref{tab:main}.}
\label{tab:ablation}
\footnotesize
\begin{tabular}{@{}l rrr@{}}
\toprule
Variant & $\Delta$Acc & $\Delta$Tok & NT \\
\midrule
\rowcolor{tabAda}
\multicolumn{1}{@{}>{\columncolor{tabAda}[0pt][\tabcolsep]}l}{\method{}} & $-0.52$ & $-40\%$
  & \multicolumn{1}{>{\columncolor{tabAda}[\tabcolsep][0pt]}r@{}}{$0.25$} \\
\midrule
Without $\mathcal{L}_{\mathrm{route}}$ & $-0.16$ & $-22\%$ & $0.00$ \\
Without $\mathcal{L}_{\mathrm{stop}}$ & $-0.40$ & $-9\%$ & $0.26$ \\
Without $\mathcal{L}_{\mathrm{fast}}$ & $-0.73$ & $-41\%$ & $0.29$ \\
\bottomrule
\end{tabular}
\end{table}

%% file: sections/conclusion.tex
\section{Conclusion}
\label{sec:conclusion}

We presented \method{}, which teaches a hybrid reasoning model by self-distillation from a frozen copy of itself to
decide when to think and when to stop, with no router or extra call at inference.
Both decisions follow one rule, to end the thinking where the answer distribution stops changing, so the training
targets need neither reference answers nor a verifier.
Across mathematics, code, science, and function calling, a single model generates 40\% fewer tokens than thinking
mode at nearly the same accuracy, the largest saving among the methods within one point of it, and spends its
thinking by difficulty, halving the wait on easy problems.
In multi-turn code and tool use, \method{} saves 23\% to 35\% of the thinking tokens at a loss of at most 2.9 points.
We hope that this verifier-free approach extends adaptive thinking to domains whose answers cannot be checked
automatically.

%% file: sections/statements.tex
\section*{Impact Statement}
This paper presents work whose goal is to advance the field of Machine Learning.
\method{} reduces the computation of reasoning models by skipping or shortening the thinking where it does not change
the answer, which lowers the cost, the latency, and the energy of serving them.
A model that thinks less can also fail on problems that need more thinking than it spends, so a deployment should
evaluate it on its own tasks.
There are many potential societal consequences of our work, none of which we feel must be specifically highlighted here.

%% file: sections/appendix.tex
\section{Derivations}
\label{app:derivations}

\subsection{The Thinking Label}
\label{app:label}

The label of \cref{eq:label} is the optimal choice in a simple trade-off.
Skipping the thinking costs $D(x)$, how much it would change the answer, and thinking costs a price $\tau$ in the same
nats, which stands for its tokens.
We do not measure this price but set $\tau$ for each domain (\cref{sec:exp_setup}).
A deterministic choice skips exactly when $D(x)<\tau$.
Since $\hat D(x)$ estimates $D(x)$ from a few samples, we make the choice soft: it skips with a probability $p$, and an
entropy bonus of weight $s$ discourages overconfident choices.
Minimizing $p\,D(x)+(1-p)\,\tau-s\,H(p)$ over $p$, with $H$ the binary entropy, gives
\begin{equation}
  p^\star=\frac{e^{-D(x)/s}}{e^{-D(x)/s}+e^{-\tau/s}}=\sigma\big((\tau-D(x))/s\big),
  \label{eq:gibbs}
\end{equation}
the label of \cref{eq:label} with $\hat D(x)$ in place of $D(x)$.
The scale $s$ thus softens the hard rule, which returns as $s\to0$.

\subsection{The Route Loss}
\label{app:route}

\Cref{eq:route} treats skipping the thinking as one event, but the model writes it as several tokens.
Let $b_1,\dots,b_K$ be the tokens between \think{} and the answer in no-think mode, which are \nlnl{}, \ethink{}, and
\nlnl{} in Qwen3 (\cref{eq:response}), and let $\rho_k=\pi_\theta(b_k\mid x,\think,b_{<k})$ be the probability of each.
The two modes part at $b_1$, where thinking mode has another token, \nl{} in Qwen3.
We call this first token after \think{} the \emph{decision token}.
Since $p_\nothink(x)\le\rho_1$, $-\log p_\nothink(x)\le-\sum_k\log\rho_k$, and $q(x)\le1$,
\begin{equation}
  \BCE\big(p_\nothink(x),q(x)\big)\le\BCE\big(\rho_1,q(x)\big)-\sum_{k=2}^{K}\log\rho_k,
  \label{eq:route_tokens}
\end{equation}
with equality when $\rho_k=1$ for all $k\ge2$, so both sides are minimized at $p_\nothink(x)=q(x)$.
Training minimizes the right-hand side.
It puts the label on the decision token and teaches the student to close the empty block after it, since the student
could otherwise still write a thinking there.

\subsection{The Survival Loss}
\label{app:survival}

This subsection derives \cref{eq:stop} from the stopping label.
The student reads a thinking $z$ of $\pi_0$ with teacher forcing and ends it at position $t$ with probability $h_t$,
which gives the probabilities $S(t)$ and $F(c)$ of \cref{eq:survival}.
All sums over $t$ run over the positions of $z$ after the decision token, up to the end where $\pi_0$ itself writes
\ethink{}, except the first position, which the auxiliary loss covers (Appendix~\ref{app:guards}).

\paragraph{Matching the stopping distribution at the checkpoints.}
The stopping label asks the thinking to have ended by $c_j$ with the target probability $F^\star_j=\mathbf{1}[j\ge
j^\star]$.
Since $1-F(c_j)=S(c_j)$, a binary cross-entropy between $F(c_j)$ and $F^\star_j$ at every checkpoint gives
\begin{equation}
  -\frac{1}{J}\sum_{j=1}^{J}\Big[F^\star_j\log F(c_j)+(1-F^\star_j)\log S(c_j)\Big].
\end{equation}
$F$ does not decrease, so reaching the target $F(c_{j^\star})=1$ already gives $F(c_j)=1$ at every later checkpoint,
and the terms after $j^\star$ add no constraint and are left out.
What remains is the first term of \cref{eq:stop},
\begin{equation}
  -\frac{1}{J}\Big[\sum_{j<j^\star}\log S(c_j)+\log F(c_{j^\star})\Big].
\end{equation}
Since $\log S(c_j)=\sum_{t\le c_j}\log(1-h_t)$, each checkpoint before the settled point constrains the stopping
probability at every position before it, not only at the checkpoint itself.

\paragraph{The share term.}
Write $\ell_t$ for the logit of \ethink{} at position $t$.
Under a softmax, $\partial h_t/\partial\ell_t=h_t(1-h_t)$, so
\begin{equation}
  \frac{\partial}{\partial\ell_t}\log(1-h_t)=-h_t.
\end{equation}
At the start of training the student is $\pi_0$, whose $h_t$ is close to zero at every position in the range of the
sums, so the survival terms hardly move these logits.
The term $\log F(c_{j^\star})$ does move them.
With all $h_t$ small, $S\approx1$ and $F(c_{j^\star})\approx\sum_{u\le c_{j^\star}}h_u$, so for $t\le c_{j^\star}$
\begin{equation}
  \frac{\partial\log F(c_{j^\star})}{\partial\ell_t}\approx\frac{h_t}{\sum_{u\le c_{j^\star}}h_u},
\end{equation}
which raises the stopping probability at every position before $c_{j^\star}$ in proportion to its share, the earliest
ones included.
The share $m=\sum_{t\ge c_{j^\star}}h_t\big/\sum_th_t$ of the stopping probability at or after the settled point
counters this.
It depends only on how the stopping probability is spread over the positions, and for $t<c_{j^\star}$
\begin{equation}
  \frac{\partial\log m}{\partial\ell_t}=-\frac{h_t(1-h_t)}{\sum_uh_u}\approx-\frac{h_t}{\sum_uh_u},
\end{equation}
which does not shrink when all $h_t$ shrink together.
Minimizing $-\log m$ therefore moves the stopping probability from the positions before $c_{j^\star}$ to the later
ones from the first step of training, and the survival terms take over once the $h_t$ have grown.

\paragraph{A thinking without a settled point.}
If no checkpoint is settled, every target is $F^\star_j=0$, the cross-entropy reduces to
$-\frac{1}{J}\sum_{j\le J}\log S(c_j)$, and the share term, which needs $c_{j^\star}$, is dropped.

\paragraph{Ending the turn inside the thinking.}
The model can also write a turn-end token inside the thinking (\tok{<|im\_end|>} in Qwen3), which ends the whole
response without an answer.
Such an exit is a failure, but \cref{eq:survival} counts it as a thinking that still runs.
With $e_t$ the probability of a turn end at position $t$, training therefore computes \cref{eq:stop} with
\begin{equation}
  S(t)=\prod_{i\le t}(1-h_i-e_i),\qquad F(c)=\sum_{t\le c}S(t-1)\,h_t,
  \label{eq:exits}
\end{equation}
which count it neither as survival nor as a proper end and reduce to \cref{eq:survival} when every $e_t$ is zero.

\section{Training Data}
\label{app:data}

\paragraph{Single-turn problems.}
\Cref{tab:data} lists the training problems of every domain and tier with their sources, \nTrainPerTier{} per tier
and \nTrainAll{} in total.
In mathematics, code, and science, the tiers follow the sources and their difficulty labels.
In function calling, they follow the expected calls: one call with a single tool offered (E), one call among several
tools or no call (M), several calls in one turn (H), and the next call in a multi-turn conversation of APIGen-MT (X).
Each tier also has a validation split of 50 problems and a signal split of 100, disjoint from the training split and
from each other, \nDevAll{} and \nSignalAll{} in total.
They come from the sources of the tier other than xLAM-60k, OpenBookQA, QASC, Codeforces, and the TACO-verified
problems of code tier E, which only the training split uses.
The validation split checks the student during training, and the signal splits of code, science, and function
calling calibrate the thresholds (Appendix~\ref{app:hparams}).
MMLU-Pro, SuperGPQA, and APIGen-MT give both training problems and test sets, and no test problem appears in any of
the three splits.

\input{tables/tab_data}

\paragraph{Multi-turn states.}
In every round, the second student of the multi-turn setup (\cref{sec:exp_setup}) plays 8 scenarios of each of the
four categories of BFCL multi-turn and 3 tasks of each domain of $\tau^2$-bench, with Gemini 3.5 Flash as the
simulated user, and 80 code problems with up to three turns.
The scenarios and tasks come from the training splits without their validation scenarios and tasks, and the code
problems from the training problems.
In the first round, before any update, these are dialogues of $\pi_0$.
At most two steps of each tool-use dialogue, and every turn after the first of a code dialogue, become states, and
states whose prompt exceeds 16{,}000 tokens are dropped.

\section{Test Sets}
\label{app:test}

\paragraph{Single-turn tests.}
\Cref{tab:evalsets} lists the single-turn test sets with the tier of each and the number of samples per problem.

\input{tables/tab_evalsets}

\paragraph{Multi-turn tests.}
BFCL multi-turn uses 400 scenarios, from the categories base, missing function, missing parameter, and long context,
with 2 samples each.
$\tau^2$-bench uses the 100 tasks of its test split (airline 20, retail 40, telecom 40) with 4 trials each, and Gemini
3.5 Flash, at low reasoning effort, replaces the official GPT models.
Code with execution feedback uses LiveCodeBench (342 problems, 2 samples each) and HumanEval+/MBPP+ (542 problems,
4 samples each) and grades the last program on all tests.

\clearpage

\section{Auxiliary Loss}
\label{app:guards}

The auxiliary loss $\mathcal{L}_{\mathrm{aux}}$ of \cref{eq:total} keeps the student's output in the format of the chat
template, shown in \cref{eq:response}.
It has four parts of weight 1, each near zero on outputs in the format of $\pi_0$.

\paragraph{Turn start.}
In thinking mode, the chat template of Qwen3 ends the prompt before \think{}, which the model writes itself.
Training appends \think{} to every prompt, so no other loss reaches the first token of the response, and its
probability drifts.
A student trained without this part wrote \ethink{} as its first token on 64\% to 77\% of the samples of ARC,
MMLU-Pro, and GPQA Diamond, which bypasses the decision token.
The part $-\log\pi_\theta(\think\mid x)$ keeps \think{} at the start of the response.

\paragraph{Early close and nesting.}
A thinking of $\pi_0$ never ends within a few tokens, yet students trained without this part learned to close the
thinking right after opening it.
On the student's think rollouts, the part
\begin{equation}
  -\log\big(1-h_1-\pi_\theta(\think\mid x,\think\,\nl)\big)-\frac{1}{K}\sum_{t=2}^{K+1}\log(1-h_t)
  \label{eq:guard_close}
\end{equation}
keeps the first token of a thinking from closing it or opening a second thinking block, and the next $K$ tokens from
closing it.
The rollouts themselves are sampled with \ethink{} and \think{} banned as the first token of the thinking.

\paragraph{Turn end.}
Raising $h_t$ also raises $e_t$, the probability of ending the whole response inside the thinking, which $\pi_0$
never does.
Students trained without this part learned to write their answer inside the thinking and then end the turn, which
leaves no answer to grade.
\Cref{eq:exits} counts such an exit neither as survival nor as a proper end, so the stopping target does not reward
it, and the part
\begin{equation}
  -\sum_{t=1}^{|z|}\log(1-e_t),
  \label{eq:guard_end}
\end{equation}
on the student's own thinking $z$, suppresses it.

\paragraph{Answer.}
Raising $h_t$ inside the thinking can also raise the probability of \ethink{} in the answer after it, where the
survival terms do not reach.
On the answer $A$ that follows the thinking of $\pi_0$ in the survival loss, the part
\begin{equation}
  -\sum_{t\in A}\log(1-h_t),
  \label{eq:guard_answer}
\end{equation}
with $h_t$ the probability of writing \ethink{} at position $t$ of $A$, keeps it out of the answer.
It comes with the survival loss, so it is not used where $\lambda=0$, as in function calling.

\paragraph{Gradient window.}
Each forward pass of the student with gradient spans at most 21{,}504 tokens, prompt included, which fits the memory
of a 40\,GB GPU.
The losses on a longer rollout use its first 21{,}504 tokens.
On a longer thinking of $\pi_0$, the survival loss keeps the checkpoints inside the window, whose labels still come
from the whole thinking.

\section{Hyperparameters and Calibration}
\label{app:hparams}

\Cref{tab:hparams} lists the hyperparameters.
A problem needs thinking when its accuracy without thinking is more than 0.1 below that with thinking.
In mathematics, $\tau=56$ and $s=3.5$, from preliminary experiments, skip 1.78\% of these problems, with the decision
sampled from the label at temperature 0.6 on samples of $\pi_0$ for 1{,}024 training problems.
Code and science set $\tau$ to skip the same share on their signal splits (Appendix~\ref{app:data}), where $\pi_0$
samples two thinkings and two responses without thinking per problem, and function calling places $\tau=2.5$ in a
sparse range of its divergences, all with $s=\tau/16$.
In code, $\tau_e$ is the largest value at which stopping the thinkings of $\pi_0$ at the first of nine cuts with
$D_c<\tau_e$ costs at most 0.25 points, and mathematics and science choose it in training on each domain alone.
The weight $\mu$, clipped to $[1/4,4]$, scales $\mathcal{L}_{\mathrm{fast}}$ so that the average of $q\bar D$, with
$\bar D$ the per-token mean divergence, matches that in mathematics.
The multi-turn states set $\tau$ by the same rule on 200 states of each kind from dialogues of $\pi_0$, 2.26 for
tool-use steps and 42.6 for code turns, with $\tau_e=0.043$ for the latter, $s=\tau/16$, and $\mu=4$.

\begin{figure}[t]
\centering
\includegraphics{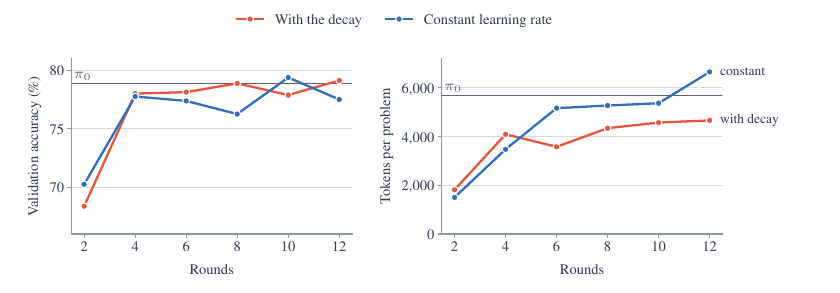}
\caption{\textbf{Without the decay of the learning rate, the thinking grows back.} Validation accuracy (left) and
generated tokens per problem (right) of the student after every second round, with one sample per problem, for the
decaying learning rate of \method{} and for a constant one. The gray lines mark $\pi_0$.}
\label{fig:lr}
\end{figure}

\paragraph{Learning rate.}
\label{app:lr}
Without the decay of the learning rate, most of the saving disappears.
With a constant learning rate, the student after the same six rounds generates only 7\% fewer tokens than thinking
mode, against 40\% with the decay, at a similar accuracy ($-0.63$ against $-0.52$ points).
It skips the thinking on more samples (35\% against 25\%), but it saves only about 10\% of the tokens in mathematics
and code, and in science it generates 2\% more than thinking mode.
The validation sets show how the thinking grows back (\cref{fig:lr}).
After the first two rounds, the student skips the thinking on most validation problems and generates the fewest
tokens, and its tokens grow as its accuracy recovers.
With a constant learning rate, they keep growing and pass those of $\pi_0$ after twelve rounds, while with the decay
they stay between 3{,}578 and 4{,}660 from the fourth round on, at a validation accuracy close to that of $\pi_0$.

\input{tables/tab_hparams}

\section{Baselines}
\label{app:baselines}

\Cref{tab:budget} gives every thinking budget, both budgets of L1-Max, and every threshold of DEER.
The released models answer the same prompts as thinking mode, each through its own chat template, and only L1-Max
adds an instruction.

\paragraph{Thinking budget.}
We replay the budget on the samples of thinking mode.
A thinking that ends within the budget keeps its answer, and a longer one is cut at the budget and closed with the
early-stop text of Qwen3 \citep{yang2025qwen3}, ``Considering the limited time by the user, I have to give the
solution based on the thinking directly now.'', after which the model writes the answer.

\paragraph{Mid-Think.}
We use the training-free format of \citet{yang2026midthink}, as in its Table 3 and in the prompt builder of the
authors' code, and not its variant trained with reinforcement learning.
After the empty thinking block of the official no-think template, the prompt adds \texttt{<reason>}, a newline, and
``Okay'', and the model continues the reasoning, closes it with \texttt{</reason>}, and answers.
We grade the answer after \texttt{</reason>}, or the reasoning when nothing follows it, since about a fifth of the
samples never close the reasoning block.
We count the reasoning block as the thinking of Mid-Think, so none of its samples is without thinking.

\paragraph{DEER.}
We follow the authors' implementation for Qwen3 and replay it on the samples of thinking mode in mathematics and
science.
At each of the first ten occurrences of ``Wait'', the model writes a trial answer of at most 20 tokens after an answer
inducer, sampled at temperature 1.0.
Its confidence is the geometric mean of the probabilities of the trial tokens after the first, and zero unless the
most likely token at the last position of the trial is \ethink{}.
The thinking exits at the first check whose confidence exceeds the threshold, and the tokens count the thinking up to
the exit, the answer, and every trial.

\paragraph{NoWait.}
Inside the thinking, we ban every token that contains, as a whole word, one of the 17 keywords of
\citet{wang2025nowait} (wait, alternatively, hmm, but, however, alternative, another, check, double-check, oh, maybe,
verify, other, again, now, ah, and any), an inflection of one, or a compound such as ``recheck''.
This removes 172 tokens of the vocabulary of Qwen3.

\paragraph{DART.}
We follow the budget router that the authors release and decide with our graders whether two answers agree.
DART first samples two drafts without thinking, at temperature 0.7 and with up to 512 tokens each.
They agree when they have equivalent last boxed answers in mathematics, the same letter in science, and the same calls
in any order in function calling, and in code when their programs give the same outputs on the inputs of the tests
that the problem statement shows, without the expected outputs.
If they agree, DART returns the first draft.
Otherwise the model thinks anew at temperature 0.6, first with a budget of 1{,}024 tokens and then with 2{,}048.
A thinking that reaches the budget is closed with \ethink{}, and the answer that follows has up to 8{,}192 tokens.
DART returns the first of these answers whose thinking ended within the budget or that agrees with the first draft
that has an answer, and if neither budget gives one, it falls back to an answer without thinking at temperature 0.
The tokens count everything generated, both drafts and every attempt included, and the samples without thinking are
those on which DART returns a draft or falls back.

\paragraph{CRISP.}
We use the checkpoint that the authors release on Hugging Face, \texttt{pb09204048/CRISP-Qwen3-8B-v2} at step 99.
Its teacher instruction is the second, difficulty-aware version that its model card marks as the default:
on top of asking for concise and direct reasoning, it reminds the teacher not to over-compress hard and multi-step
problems and to keep case analyses, edge cases, and the final check.
All other settings equal those of the first version.

\paragraph{L1-Max.}
We use the released weights \texttt{l3lab/L1-Qwen3-8B-Max} and append ``Think for maximum $N$ tokens.'' to the last
user message, with $N$ of 2{,}048 or 4{,}096.
The limit stays at 32{,}768 tokens, while the evaluation of L1-Max in the authors' repository stops at 8{,}192
tokens.

\paragraph{TERMINATOR.}
We use the released predictor \texttt{acnagle/Terminator-Qwen3-8B} with its default rule, which ends the thinking
once more than half of the last 10 predictions exceed 0.7, and run it over the thinkings of the samples of thinking
mode, as in the authors' evaluation.
Where it exits, we append the exit message of the released code, ``I've run out of thinking tokens. I need to commit
to a final answer.'', and \ethink{}, and the model answers within 8{,}192 tokens and 32{,}768 in total.
The predictor reads only the tokens before each position, so it exits where it would during generation, and a
thinking on which it does not exit keeps its answer.

\input{tables/tab_budget}

\section{Results by Difficulty}
\label{app:tiers}

\Cref{tab:tiers} breaks down the results of \method{} by the difficulty tiers of the test sets in every domain.

\input{tables/tab_tiers}

\section{A Second Base Model}
\label{app:base2}

We repeat the comparison of \cref{tab:main} with Qwen3.5-9B \citep{qwen2026qwen35} as the base model, on the same test
problems with the same pairing (\cref{tab:base2}).

\input{tables/tab_base2}

\paragraph{Setup.}
Thinking mode, \method{}, and the baselines sample with the settings that the model card of Qwen3.5-9B recommends
for thinking on general tasks, temperature 1.0, top-$p$ 0.95, top-$k$ 20, and a presence penalty of 1.5, with up to
81{,}920 tokens, except that DART keeps its own temperatures and limits.
No-think mode uses the official no-think template with the settings that the card recommends without thinking on
general tasks, temperature 0.7 and top-$p$ 0.8, with the same top-$k$ and penalty.
\method{} is trained as in \cref{sec:exp_setup}, with Qwen3.5-9B as $\pi_0$ and these settings in its rollouts.
The thresholds $\tau$ and the weights $\mu$ follow the rules of Appendix~\ref{app:hparams} in all four domains, on the
signal splits sampled from Qwen3.5-9B, with Qwen3-8B in mathematics as the reference for the skipped share and for
the size of $\mathcal{L}_{\mathrm{fast}}$.
The threshold $\tau_e$ follows the rule of code, a loss of at most 0.25 points, in mathematics, science, and code,
except that code allows one point from the seventh round on, since the value for 0.25 points stops only 5\% of the
thinkings of $\pi_0$ in code.
The gradient window spans 49{,}152 tokens on 80\,GB GPUs, for the longer thinkings of Qwen3.5-9B, and the auxiliary
loss has no turn-start part, since the template of Qwen3.5-9B opens the thinking itself.
The results come from the snapshot after ten rounds.
The baselines follow Appendix~\ref{app:baselines}, and NoWait bans 175 tokens of the vocabulary of Qwen3.5-9B.
After a cut by a thinking budget, the answer can use the rest of the 81{,}920 tokens, since Qwen3.5-9B often continues
to reason in the answer.
None of the trained baselines has released weights for Qwen3.5-9B.

\paragraph{Results.}
Over all test sets, \method{} generates 42\% fewer tokens than thinking mode at an accuracy 1.32 points lower, against
40\% fewer and 0.52 points lower with Qwen3-8B, while the other methods within 1.5 points of thinking mode save at most
30\%.
No-think mode saves 75\% of the tokens but loses 2.85 points, against 6.66 with Qwen3-8B, and \method{} skips the
thinking on 58\% of the samples, against 25\% with Qwen3-8B.

\section{Limitations}
\label{app:limitations}

Since the labels come from $\pi_0$, the student inherits its judgment of when thinking changes the answer, including
where $\pi_0$ settles on a wrong answer.
The thresholds $\tau$ and $\tau_e$ are set for each domain rather than learned.
In dialogues, the label of a step measures how thinking changes the answer of that step, not its effect on the steps
that follow.
Labeling a step also costs more as the dialogue grows, since every state carries the dialogue so far as its prompt,
and we leave out states whose prompt exceeds 16{,}000 tokens.
We leave to future work the collaboration of long and short thinking across the steps of coding agents
\citep{yang2024sweagent} on software-engineering benchmarks such as SWE-bench \citep{jimenez2024swebench}, and its
internalization into one model by self-distillation.

%% file: tables/tab_data.tex
\begin{table}[t]
\centering
\caption{\textbf{Training data.} Problems per domain and difficulty tier (E easy, M medium, H hard, X extreme) and their sources. Every tier has \nTrainPerTier{} training problems. The validation and signal splits (50 and 100 problems per tier) are disjoint from them.}
\label{tab:data}
\footnotesize
\setlength{\tabcolsep}{4pt}
\begin{tabular}{@{}llp{0.62\linewidth}r@{}}
\toprule
Domain & Tier & Sources (training problems) & Train \\
\midrule
\multirow{4}{*}{Math} & E & GSM8K~\citep{cobbe2021gsm8k}: 2{,}000 & 2{,}000 \\
 & M & MATH~\citep{hendrycks2021math} (levels 1--3): 2{,}000 & 2{,}000 \\
 & H & MATH~\citep{hendrycks2021math} (levels 4--5): 2{,}000 & 2{,}000 \\
 & X & DeepScaleR~\citep{luo2025deepscaler}: 2{,}000 & 2{,}000 \\
\midrule
\multirow{4}{*}{Code} & E & TACO-verified~\citep{li2023taco,li2024tacoverified} (easy, Codewars and GeeksforGeeks): 1{,}014; LeetCodeDataset~\citep{xia2025leetcodedataset} (easy): 534; MBPP~\citep{austin2021mbpp}: 452 & 2{,}000 \\
 & M & TACO-verified~\citep{li2023taco,li2024tacoverified} (easy, contest sites): 1{,}340; LeetCodeDataset~\citep{xia2025leetcodedataset} (medium): 660 & 2{,}000 \\
 & H & TACO-verified~\citep{li2023taco,li2024tacoverified} (medium, medium-hard): 1{,}660; LeetCodeDataset~\citep{xia2025leetcodedataset} (hard): 340 & 2{,}000 \\
 & X & TACO-verified~\citep{li2023taco,li2024tacoverified} (hard, very hard): 1{,}388; Codeforces~\citep{penedo2025codeforces} (rating $\geq$ 1900): 612 & 2{,}000 \\
\midrule
\multirow{4}{*}{Science} & E & ARC-Easy~\citep{clark2018arc}: 2{,}000 & 2{,}000 \\
 & M & ARC-Challenge~\citep{clark2018arc}: 1{,}259; OpenBookQA~\citep{mihaylov2018openbookqa}: 526; QASC~\citep{khot2020qasc}: 215 & 2{,}000 \\
 & H & MMLU-Pro~\citep{wang2024mmlupro} (STEM): 2{,}000 & 2{,}000 \\
 & X & SuperGPQA~\citep{du2025supergpqa} (STEM): 2{,}000 & 2{,}000 \\
\midrule
\multirow{4}{*}{Function calling} & E & ToolACE~\citep{liu2025toolace}: 1{,}206; xLAM-60k~\citep{liu2024apigen}: 652; Hermes FC~\citep{hermes2024fc}: 142 & 2{,}000 \\
 & M & ToolACE~\citep{liu2025toolace}: 1{,}903; Hermes FC~\citep{hermes2024fc}: 97 & 2{,}000 \\
 & H & ToolACE~\citep{liu2025toolace}: 1{,}777; Hermes FC~\citep{hermes2024fc}: 223 & 2{,}000 \\
 & X & APIGen-MT~\citep{prabhakar2025apigenmt}: 2{,}000 & 2{,}000 \\
\bottomrule
\end{tabular}
\end{table}

%% file: tables/tab_evalsets.tex
\begin{table}[t]
\centering
\caption{\textbf{Test sets.} \nEvalSets{} sets with \nEvalProblems{} problems. Tiers: the difficulty tier of each problem (problem counts when a set spans several). Samples: generations per problem, accuracy averaged over them.}
\label{tab:evalsets}
\footnotesize
\setlength{\tabcolsep}{4pt}
\begin{tabular}{@{}lllrr@{}}
\toprule
Domain & Test set & Tiers & Problems & Samples \\
\midrule
\multirow{7}{*}{Math} & GSM8K~\citep{cobbe2021gsm8k} & E & 1{,}319 & 4 \\
 & MATH-500~\citep{lightman2024verify} & M 238, H 262 & 500 & 4 \\
 & Minerva Math~\citep{lewkowycz2022minerva} & H & 272 & 4 \\
 & OlympiadBench (English, text only)~\citep{he2024olympiadbench} & X & 674 & 4 \\
 & AMC23~\citep{maa2023amc} & X & 40 & 16 \\
 & AIME24~\citep{maa2024aime} & X & 30 & 16 \\
 & AIME25~\citep{zhang2025aime25} & X & 30 & 16 \\
\midrule
\multirow{3}{*}{Code} & HumanEval+~\citep{liu2023evalplus} & E & 164 & 4 \\
 & MBPP+~\citep{liu2023evalplus} & E & 378 & 4 \\
 & LiveCodeBench (2024-09 to 2025-04)~\citep{jain2025livecodebench} & M 84, H 104, X 154 & 342 & 4 \\
\midrule
\multirow{5}{*}{Science} & ARC-Easy (test subset)~\citep{clark2018arc} & E & 500 & 2 \\
 & ARC-Challenge~\citep{clark2018arc} & M & 1{,}172 & 2 \\
 & MMLU-Pro STEM (held out)~\citep{wang2024mmlupro} & H & 1{,}000 & 4 \\
 & SuperGPQA (held out)~\citep{du2025supergpqa} & X & 1{,}000 & 4 \\
 & GPQA Diamond~\citep{rein2023gpqa} & X & 198 & 8 \\
\midrule
\multirow{10}{*}{Function calling} & BFCL simple~\citep{patil2025bfcl} & E & 400 & 4 \\
 & BFCL live simple~\citep{patil2025bfcl} & E & 258 & 4 \\
 & BFCL multiple~\citep{patil2025bfcl} & M & 200 & 4 \\
 & BFCL live multiple~\citep{patil2025bfcl} & M & 1{,}053 & 2 \\
 & BFCL irrelevance~\citep{patil2025bfcl} & M & 240 & 4 \\
 & BFCL parallel~\citep{patil2025bfcl} & H & 200 & 4 \\
 & BFCL live parallel~\citep{patil2025bfcl} & H & 16 & 8 \\
 & BFCL parallel multiple~\citep{patil2025bfcl} & X & 200 & 4 \\
 & BFCL live parallel multiple~\citep{patil2025bfcl} & X & 24 & 8 \\
 & APIGen-MT (held out)~\citep{prabhakar2025apigenmt} & X & 295 & 4 \\
\bottomrule
\end{tabular}
\end{table}

%% file: tables/tab_hparams.tex
\begin{table*}[t]
\centering
\caption{\textbf{Hyperparameters.} Top: values set for each domain. Bottom: settings that all domains share. --: not
used.}
\label{tab:hparams}
\footnotesize
\begin{tabular}{@{}lcccc@{}}
\toprule
Per domain & Math & Code & Science & Function calling \\
\midrule
Threshold $\tau$ of the thinking label & 56 & 38.14 & 74.42 & 2.5 \\
Scale $s=\tau/16$ of the thinking label & 3.5 & 2.384 & 4.651 & 0.156 \\
Weight $\mu$ of $\mathcal{L}_{\mathrm{fast}}$ & 1.0 & 3.226 & 1.388 & 4.0 \\
Threshold $\tau_e$ of the stopping label & 0.012 & 0.11 & 0.038 & -- \\
Weight $\lambda$ of $\mathcal{L}_{\mathrm{stop}}$ & 1.0 & 1.0 & 1.0 & 0 \\
\bottomrule
\end{tabular}
\par\medskip
\begin{tabular}{@{}lp{0.62\textwidth}@{}}
\toprule
Shared & Value \\
\midrule
Weight $\beta$ of $\mathcal{L}_{\mathrm{slow}}$, floor $\beta_{\min}$ & 0.2, 0.1 \\
Auxiliary loss (Appendix~\ref{app:guards}) & weight 1 per part, early-close window $K=8$ \\
Rollouts per prompt & $\pi_0$: 2 think and 2 no-think, student: 1 think and 2 no-think \\
Checkpoints $J$ of a thinking & up to 20, one random sentence end per equal span \\
LoRA & rank 64, $\alpha=128$, all attention and MLP projections \\
Optimizer & AdamW, gradient norm clipped at 1.0 \\
Learning rate & 16 warm-up steps to $5\times10^{-5}$, a cosine down to $1\times10^{-5}$ at step 32, then constant \\
Round & \nPerRound{} prompts (\nPerDomainRound{} per domain), \nStepsPerRound{} steps of \nStepProblems{} prompts \\
Rounds & 12, a snapshot every 2, results after 6 \\
Rollout sampling, thinking mode & temperature 0.6, top-$p$ 0.95, top-$k$ 20, up to 32{,}768 thinking tokens \\
Rollout sampling, no-think mode & temperature 0.7, top-$p$ 0.8, top-$k$ 20, up to 4{,}096 tokens \\
Tokens per forward pass with gradient & at most 21{,}504, prompt included \\
\bottomrule
\end{tabular}
\end{table*}

%% file: tables/tab_budget.tex
\begin{table*}[t]
\centering
\caption{\textbf{Thinking budgets and early exit.} Paired difference in accuracy against thinking mode ($\Delta$Acc,
points) and change in tokens ($\Delta$Tok), as in \cref{tab:main}, for the thinking budgets of 1k to 16k tokens, the two
budgets of L1-Max, and the three thresholds of DEER. $^\dagger$Mathematics and science only.}
\label{tab:budget}
\footnotesize
\setlength{\tabcolsep}{4.5pt}
\begin{tabular}{@{}l rr rr rr rr rr@{}}
\toprule
\multirow{2}{*}{Method} & \multicolumn{2}{c}{Math} & \multicolumn{2}{c}{Code} & \multicolumn{2}{c}{Science}
  & \multicolumn{2}{c}{Function calling} & \multicolumn{2}{c}{All} \\
\cmidrule(lr){2-3}\cmidrule(lr){4-5}\cmidrule(lr){6-7}\cmidrule(lr){8-9}\cmidrule(l){10-11}
 & $\Delta$Acc & $\Delta$Tok & $\Delta$Acc & $\Delta$Tok & $\Delta$Acc & $\Delta$Tok & $\Delta$Acc & $\Delta$Tok
 & $\Delta$Acc & $\Delta$Tok \\
\midrule
Thinking budget 1k & $-6.28$ & $-70\%$ & $-9.81$ & $-70\%$ & $-4.68$ & $-68\%$
  & $-0.32$ & $-15\%$ & $-4.35$ & $-67\%$ \\
Thinking budget 2k & $-5.02$ & $-58\%$ & $-7.15$ & $-61\%$ & $-3.35$ & $-57\%$
  & $+0.01$ & $-8\%$ & $-3.20$ & $-57\%$ \\
Thinking budget 4k & $-3.33$ & $-43\%$ & $-4.75$ & $-50\%$ & $-2.03$ & $-41\%$
  & $+0.06$ & $-5\%$ & $-2.04$ & $-42\%$ \\
Thinking budget 8k & $-1.56$ & $-25\%$ & $-2.21$ & $-35\%$ & $-1.16$ & $-21\%$
  & $+0.05$ & $-4\%$ & $-1.02$ & $-24\%$ \\
Thinking budget 16k & $-0.14$ & $-9\%$ & $-0.03$ & $-14\%$ & $-0.21$ & $-4\%$
  & $+0.05$ & $-3\%$ & $-0.11$ & $-7\%$ \\
\midrule
L1-Max 2k & $-7.13$ & $-81\%$ & $-9.70$ & $-85\%$ & $-4.55$ & $-80\%$
  & $-2.18$ & $-13\%$ & $-5.04$ & $-79\%$ \\
L1-Max 4k & $-4.17$ & $-49\%$ & $-5.88$ & $-70\%$ & $-5.22$ & $-29\%$
  & $-1.55$ & $+39\%$ & $-3.98$ & $-41\%$ \\
\midrule
DEER (0.90) & $-0.67$ & $-26\%$ & -- & -- & $-3.69$ & $-49\%$ & -- & --
  & $-2.41^\dagger$ & $-38\%^\dagger$ \\
DEER (0.95) & $-0.54$ & $-23\%$ & -- & -- & $-2.93$ & $-41\%$ & -- & --
  & $-1.92^\dagger$ & $-33\%^\dagger$ \\
DEER (0.98) & $-0.46$ & $-21\%$ & -- & -- & $-2.09$ & $-33\%$ & -- & --
  & $-1.40^\dagger$ & $-28\%^\dagger$ \\
\bottomrule
\end{tabular}
\end{table*}

%% file: tables/tab_tiers.tex
\begin{table*}[t]
\centering
\caption{\textbf{Results of \method{} by difficulty tier.} Paired difference in accuracy against thinking mode
($\Delta$Acc, points), change in tokens ($\Delta$Tok), and share of samples without thinking (NT) by the difficulty
tiers of the test sets, from E (easiest) to X (hardest).}
\label{tab:tiers}
\footnotesize
\setlength{\tabcolsep}{4pt}
\begin{tabular}{@{}c rrr rrr rrr rrr rrr@{}}
\toprule
\multirow{2}{*}{Tier} & \multicolumn{3}{c}{Math} & \multicolumn{3}{c}{Code} & \multicolumn{3}{c}{Science}
  & \multicolumn{3}{c}{Function calling} & \multicolumn{3}{c}{All} \\
\cmidrule(lr){2-4}\cmidrule(lr){5-7}\cmidrule(lr){8-10}\cmidrule(lr){11-13}\cmidrule(l){14-16}
 & $\Delta$Acc & $\Delta$Tok & NT & $\Delta$Acc & $\Delta$Tok & NT & $\Delta$Acc & $\Delta$Tok & NT
 & $\Delta$Acc & $\Delta$Tok & NT & $\Delta$Acc & $\Delta$Tok & NT \\
\midrule
E & $-1.36$ & $-70\%$ & $0.60$ & $-0.05$ & $-36\%$ & $0.00$ & $-0.20$ & $-27\%$ & $0.01$
  & $-2.13$ & $-62\%$ & $0.64$ & $-1.10$ & $-55\%$ & $0.40$ \\
M & $+0.63$ & $-54\%$ & $0.40$ & $-0.60$ & $-32\%$ & $0.00$ & $-0.09$ & $-30\%$ & $0.01$
  & $+0.47$ & $-49\%$ & $0.53$ & $+0.23$ & $-39\%$ & $0.30$ \\
H & $-2.25$ & $-42\%$ & $0.13$ & $-4.09$ & $-29\%$ & $0.00$ & $-0.45$ & $-40\%$ & $0.00$
  & $-0.64$ & $-45\%$ & $0.48$ & $-1.19$ & $-39\%$ & $0.09$ \\
X & $+2.45$ & $-32\%$ & $0.09$ & $-1.95$ & $-34\%$ & $0.00$ & $-1.74$ & $-40\%$ & $0.00$
  & $-0.29$ & $-54\%$ & $0.47$ & $-0.24$ & $-36\%$ & $0.12$ \\
\bottomrule
\end{tabular}
\end{table*}

%% file: tables/tab_base2.tex
\begin{table*}[t]
\centering
\caption{\textbf{With Qwen3.5-9B as the base model, \method{} saves the most tokens overall among the methods within
1.5 points of thinking mode.} The first row gives the accuracy (\%) and mean tokens per problem of thinking mode, and
the other rows $\Delta$Acc, $\Delta$Tok, and NT as in \cref{tab:main}. \textcolor{tabMute}{Gray}: more than 1.5
points below thinking mode in that domain (one point in \cref{tab:main}). \textcolor{tabSave}{Amber}: $\Delta$Tok
$< -30\%$ within 1.5 points. \textbf{Bold}: the largest saving among the methods within 1.5 points.
$^\dagger$Mathematics and science only.}
\label{tab:base2}
\footnotesize
\setlength{\tabcolsep}{4pt}
\begin{tabular}{@{}l rr rr rr rr rrr@{}}
\toprule
\multirow{2}{*}{Method} & \multicolumn{2}{c}{Math} & \multicolumn{2}{c}{Code} & \multicolumn{2}{c}{Science}
  & \multicolumn{2}{c}{Function calling} & \multicolumn{3}{c}{All} \\
\cmidrule(lr){2-3}\cmidrule(lr){4-5}\cmidrule(lr){6-7}\cmidrule(lr){8-9}\cmidrule(l){10-12}
 & $\Delta$Acc & $\Delta$Tok & $\Delta$Acc & $\Delta$Tok & $\Delta$Acc & $\Delta$Tok & $\Delta$Acc & $\Delta$Tok
 & $\Delta$Acc & $\Delta$Tok & NT \\
\midrule
Thinking mode & \textit{89.9} & \textit{10{,}599} & \textit{76.0} & \textit{15{,}718} & \textit{84.1}
  & \textit{10{,}384} & \textit{79.0} & \textit{266} & \textit{83.6} & \textit{8{,}112} & $0.00$ \\
No-think mode & \textcolor{tabMute}{$-3.32$} & \textcolor{tabMute}{$-65\%$} & \textcolor{tabMute}{$-8.31$}
  & \textcolor{tabMute}{$-77\%$} & \textcolor{tabMute}{$-1.84$} & \textcolor{tabMute}{$-82\%$}
  & \textcolor{tabMute}{$-2.06$} & \textcolor{tabMute}{$-67\%$} & \textcolor{tabMute}{$-2.85$}
  & \textcolor{tabMute}{$-75\%$} & $1.00$ \\
\midrule
Thinking budget 8k & $-0.28$ & $-19\%$ & \textcolor{tabMute}{$-2.04$} & \textcolor{tabMute}{$-14\%$} & $-0.32$
  & $-26\%$ & $+0.01$ & $+2\%$ & $-0.36$ & $-21\%$ & $0.00$ \\
Thinking budget 4k & $-0.21$ & $-24\%$ & \textcolor{tabMute}{$-2.69$} & \textcolor{tabMute}{$-16\%$} & $-0.31$
  & \textcolor{tabSave}{$-32\%$} & $+0.01$ & $+1\%$ & $-0.39$ & $-26\%$ & $0.00$ \\
Mid-Think & \textcolor{tabMute}{$-2.28$} & \textcolor{tabMute}{$-73\%$} & \textcolor{tabMute}{$-4.07$}
  & \textcolor{tabMute}{$-68\%$} & \textcolor{tabMute}{$-1.87$} & \textcolor{tabMute}{$-78\%$}
  & \textcolor{tabMute}{$-13.12$} & \textcolor{tabMute}{$-5\%$} & \textcolor{tabMute}{$-5.26$}
  & \textcolor{tabMute}{$-74\%$} & $0.00$ \\
NoWait & $-0.28$ & $-17\%$ & \textcolor{tabMute}{$-2.80$} & \textcolor{tabMute}{$-27\%$} & $-0.33$ & $-18\%$
  & $-0.92$ & $-5\%$ & $-0.68$ & $-19\%$ & $0.00$ \\
DEER & $-0.92$ & $-26\%$ & -- & -- & $-0.20$ & \textcolor{tabSave}{\boldmath$-33\%$} & -- & --
  & $-0.51^\dagger$ & $-30\%^\dagger$ & $0.00$ \\
DART & \textcolor{tabMute}{$-5.11$} & \textcolor{tabMute}{$-22\%$} & \textcolor{tabMute}{$-7.98$}
  & \textcolor{tabMute}{$-37\%$} & \textcolor{tabMute}{$-2.54$} & \textcolor{tabMute}{$-15\%$} & $-0.16$ & $-24\%$
  & \textcolor{tabMute}{$-3.04$} & \textcolor{tabMute}{$-21\%$} & $0.86$ \\
\midrule
\rowcolor{tabAda}
\multicolumn{1}{@{}>{\columncolor{tabAda}[0pt][\tabcolsep]}l}{\method{} (ours)}
  & $-1.03$ & \textcolor{tabSave}{\boldmath$-38\%$} & $-1.33$ & \boldmath$-7\%$ & \textcolor{tabMute}{$-1.61$}
  & \textcolor{tabMute}{$-57\%$} & $-1.23$ & \textcolor{tabSave}{\boldmath$-34\%$} & $-1.32$
  & \textcolor{tabSave}{\boldmath$-42\%$} & \multicolumn{1}{>{\columncolor{tabAda}[\tabcolsep][0pt]}r@{}}{$0.58$} \\
\bottomrule
\end{tabular}
\end{table*}